\documentclass[letterpaper,journal]{IEEEtran}
\usepackage{amsmath,amsfonts,amssymb}
\usepackage{array}
\usepackage[caption=false,font=footnotesize]{subfig}
\usepackage{textcomp}
\usepackage{stfloats}
\usepackage{url}
\usepackage{color}
\usepackage{float}
\usepackage{placeins}
\usepackage{verbatim}
\usepackage{graphicx}
\usepackage{multirow} 
\usepackage{gensymb}
\usepackage{makecell}
\usepackage{siunitx}
\usepackage{booktabs}
\usepackage{array}
\usepackage{hyperref}
\usepackage[ruled,vlined,linesnumbered]{algorithm2e}
\usepackage[dvipsnames]{xcolor}
\definecolor{gain}{RGB}{34,139,34}
\definecolor{loss}{RGB}{255,0,0}
\usepackage{pifont}
\usepackage{breqn}
\hypersetup{
    colorlinks=true,
    linkcolor=blue,
    filecolor=magenta,      
    urlcolor=cyan,
    pdftitle={GeoDDLT: Depth-Decoupled Landmark Transport for Large-Scale Aerial Visual Geo-Localization},
    pdfpagemode=FullScreen,
    }
\usepackage[numbers,compress]{natbib}

\definecolor{GeoDDLTAddedColor}{RGB}{210,45,55}
\newif\ifGeoDDLTReview
\GeoDDLTReviewfalse
\newcommand{\GeoDDLTReviewStyle}{%
  \ifGeoDDLTReview
    \color{GeoDDLTAddedColor}%
    \hypersetup{linkcolor=GeoDDLTAddedColor,citecolor=GeoDDLTAddedColor,urlcolor=GeoDDLTAddedColor}%
  \fi
}
\DeclareRobustCommand{\GeoDDLTAdded}[1]{{\GeoDDLTReviewStyle #1}}
\makeatletter
\AtBeginDocument{\let\GeoDDLTBaseFloatBoxReset\@floatboxreset}
\newenvironment{GeoDDLTAddedBlock}{%
  \par\begingroup
  \GeoDDLTReviewStyle
  \ifGeoDDLTReview
    \def\@floatboxreset{\GeoDDLTBaseFloatBoxReset\GeoDDLTReviewStyle}%
  \fi
}{\par\endgroup}
\makeatother
\newif\ifGeoDDLTLineNumbers
\GeoDDLTLineNumbersfalse
\ifGeoDDLTLineNumbers
\usepackage[switch,mathlines]{lineno}

\modulolinenumbers[1]
\makeatletter
\AtBeginDocument{%
  \RemoveFromHook{build/column/before}[lineno]%
  \def\@LN@makecol{%
    \@LN@orig@makecol
    \setbox\@outputbox\vbox{%
      \boxmaxdepth\@maxdepth
      \protected@write\@auxout{}{%
        \string\def\string\@LN@column{\if@firstcolumn1\else2\fi}}%
       \box\@outputbox}}}
\makeatother
\else
\makeatletter
\providecommand\@LN[2]{}
\makeatother
\fi
\providecommand\linelabel[1]{}

\begin{document}
\title{\GeoDDLTAdded{GeoDDLT: Depth-Decoupled Landmark Transport for Large-Scale Aerial Visual Geo-Localization}}

\author{Mengfan He$^{1\dagger}$, Liangzheng Sun$^{2\dagger}$, Xingyu Shao$^{1}$, Chunyu Li$^{3}$, Chao Chen$^{1}$ and Ziyang Meng$^{1*}$
\thanks{1. M. He, X. Shao, C. Chen and Z. Meng are with the Department of Precision Instrument, Tsinghua University, Beijing, 100084, China. E-mails: {hmf21@mails.tsinghua.edu.cn} (M. He), {shao-xy21@mails.tsinghua.edu.cn} (X. Shao), {chao-chen26@mails.tsinghua.edu.cn} (C. Chen), {ziyangmeng@mail.tsinghua.edu.cn} (Z. Meng).}
\thanks{2. L. Sun is with the School of Instrument Science and Opto-Electronics Engineering, Beijing Information Science and Technology University, Beijing 100192, China. E-mail: {2023030031@bistu.edu.cn}.}
\thanks{3. C. Li is with the School of Aerospace Engineering, Beijing Institute of Technology, Beijing 100081, China. E-mail: {lcyfly1@163.com}.}
\thanks{$^{\dagger}$ These authors contribute equally to
this work.}
\thanks{* Corresponding author: Ziyang Meng.}
}

\maketitle

\pagestyle{plain}
\thispagestyle{plain}

\ifGeoDDLTLineNumbers\linenumbers\fi
\begin{abstract}
This paper investigates aerial visual place recognition (VPR) for robust localization in large-scale environments where Global Navigation Satellite System (GNSS) signals are unavailable. 
Existing VPR methods, primarily developed for ground platforms, face substantial appearance, altitude, and viewpoint changes in aerial--satellite matching, together with limited large-scale training data and the
absence of standardized, aerial-specific benchmarks.
\GeoDDLTAdded{To address these challenges, we propose GeoDDLT, a retrieval framework relying on Depth-Decoupled Landmark Transport (DDLT). 
DDLT retains the final four DINOv2 feature states as separate branches, learns an independent landmark-transport space at each depth, and combines their normalized outputs only after aggregation into one 5,120-D descriptor. 
Constrained Adaptation (ConAda) updates selected backbone weight matrices while preserving their Frobenius norms, and Bidirectional Role-Conditioned Memory (BiRCM) supplies different-place, cross-view hard negatives for depth-specific supervision.}
We further introduce Aero-Cities, a large-scale aerial--satellite training dataset containing more than 325,000 aligned images across approximately 500~\si{km^2} of urban and natural regions. 
Its supervision is assessed on ZAG (Zero-shot Aerial-based Geo-localization), a standardized evaluation suite comprising six public aerial-based VPR datasets.
\GeoDDLTAdded{Under the reported cross-domain retraining protocol, GeoDDLT achieves mean Recall@1/Recall@5 (R@1/R@5) of 90.03/95.88.
Controlled experiments support the contributions of independent depth-specific transport and the two training mechanisms, while comparisons across training resources also demonstrate the broader value of Aero-Cities.} 
Finally, a novel verification module, Geographic Neighbors Verification (GNV), uses the spatial relationships among retrieved candidates to improve retrieval reliability.
All the datasets, benchmarks, and source code are made publicly available at \url{https://github.com/hmf21/GeoDDLT}
\end{abstract}

\begin{IEEEkeywords}
Aerial visual geo-localization, visual place recognition, cross-view image retrieval, \GeoDDLTAdded{foundation models.}
\end{IEEEkeywords}

\begin{figure}[t]
    \centering
    \includegraphics[width=\linewidth]{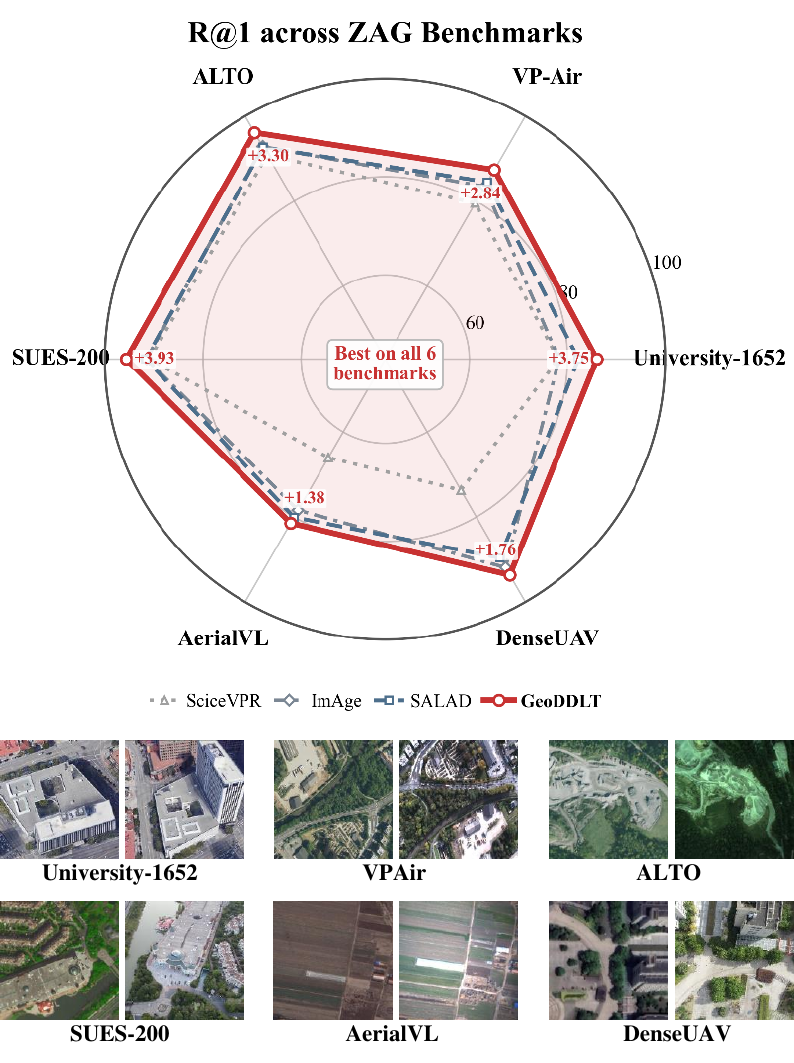}
    \vspace{-1.0ex}
    \caption{
    \GeoDDLTAdded{Cross-domain R@1 comparison of four methods retrained under the same settings.
    Each red annotation gives GeoDDLT's absolute R@1 gain over the strongest competing method.
    GeoDDLT ranks first on all six datasets.}
    The evaluated samples shown in the bottom subfigure are drawn from the proposed ZAG benchmark (data from six standardized public aerial-based VPR datasets, including University-1652 \cite{zheng2020university}, VP-Air \cite{schleiss2022vpair}, ALTO \cite{cisneros2022alto}, SUES-200 \cite{zhu2023sues}, AerialVL \cite{he2024aerialvl}, and DenseUAV \cite{dai2023vision}).
    }
    \vspace{-3.0ex}
    \label{fig:geoddlt_zag_performance}
\end{figure}

\section{Introduction}
\IEEEPARstart{V}{isual} geo-localization has become an essential on-board technology for aerial platforms, especially in Global Navigation Satellite System (GNSS)-denied environments \cite{gyagenda2022review,couturier2021review,lowry2015visual}. 
Its key component is aerial Visual Place Recognition (VPR). 
Given a query image, aerial-based VPR identifies its location by retrieving the corresponding imagery from a pre-built, geo-referenced map database \cite{lowry2015visual}. 
Deep learning-based methods benefit from large-scale geo-tagged training datasets, such as GSV-Cities \cite{ali2022gsv}, MSLS \cite{warburg2020mapillary}, and SF-XL \cite{berton2022rethinking}, which provide effective supervision for learning place representations. 
However, these methods are mainly designed and trained for ground applications. 
Achieving comparable effectiveness in aerial domains requires both suitable aerial--satellite supervision and representations that remain discriminative under substantial cross-view appearance changes.

\begin{GeoDDLTAddedBlock}
Visual foundation models provide transferable features for VPR \cite{oquab2023dinov2,keetha2023anyloc}.
For example, SALAD \cite{izquierdo2024optimal} demonstrates the effectiveness of optimal transport aggregation, CricaVPR \cite{lu2024cricavpr} specializes foundation features through cross-image learning, and SciceVPR \cite{wan2026scicevpr} fuses the final four DINOv2 states to capture complementary representations across different semantic levels. 
These approaches generally aggregate one selected feature state or combine multiple depths before global aggregation. 
However, the former does not fully exploit complementary intermediate information, while the latter merges features from different semantic depths before their landmark assignments are learned. 
This motivates a representation that retains depth-specific evidence in independent aggregation spaces and combines it only at the descriptor level. 
Cross-domain aerial retrieval also introduces several training challenges. 
A key challenge is that direct fine-tuning updates the pretrained weights without explicit constraints.
Second, conventional hard-negative mining \cite{wang2020crossbatch} is not specifically designed for multi-depth representations.

To address these representation and training issues, we propose GeoDDLT, an aerial-based VPR framework relying on Depth-Decoupled Landmark Transport (DDLT).
DDLT constructs independent landmark-transport spaces from the final four DINOv2 feature states and combines their normalized outputs only after depth-specific aggregation, producing one descriptor for direct retrieval. 
Building on this representation, GeoDDLT introduces two complementary mechanisms for cross-domain training.
Constrained Adaptation (ConAda) constrains selected backbone weight matrices through a norm-preserving reparameterization, while Bidirectional Role-Conditioned Memory (BiRCM) supplies different-place, cross-view hard negatives to the corresponding depth-specific branches from preceding mini-batches. 
After training, the learned adaptation is directly integrated into the backbone weights, while BiRCM is used only during training and is removed at inference time. 
Therefore, the final encoder introduces no extra adapter branch or memory module.
Experiments on six benchmarks show consistent cross-domain gains over state-of-the-art methods, while controlled comparisons demonstrate the contribution of independent depth-specific transport.
\end{GeoDDLTAddedBlock}

Beyond the frame improvements, we further develop supporting resources and components for aerial-based VPR.
Existing aerial-based VPR datasets are often limited in geographic coverage \cite{xu2024uav,he2024aerialvl} or specialized to particular scenarios and viewpoints \cite{zhu2023sues,dai2023vision}, making large-scale and diverse training difficult. 
We therefore introduce Aero-Cities, a large-scale aerial--satellite dataset containing more than 325,000 aligned images over approximately 500~\si{km^2}, together with ZAG, a standardized zero-shot evaluation suite comprising six public aerial-based VPR datasets. 
\GeoDDLTAdded{We further evaluate the contribution of Aero-Cities across multiple retrieval architectures together with the architectural improvements of GeoDDLT.}
In addition, Geographic Neighbors Verification (GNV) also provides an optional reranking strategy that exploits spatial relationships among retrieved map patches without additional image encoding. 
Our main contributions are summarized as follows:

\begin{enumerate}

\item \GeoDDLTAdded{We propose GeoDDLT, a depth-decoupled retrieval framework that constructs independent landmark-transport spaces from four DINOv2 feature depths and combines them into a single descriptor.
ConAda provides constrained backbone adaptation through norm-preserving weight reparameterization, and BiRCM supplies depth-specific cross-view hard-negative supervision during training.}

\item We construct Aero-Cities, a geographically diverse aerial--satellite training dataset containing more than 325,000 aligned images across approximately 500~\si{km^2}, \GeoDDLTAdded{and use it as the main training source for GeoDDLT to improve cross-scene generalization.} 
We also assemble six public datasets into the ZAG evaluation suite. 
\GeoDDLTAdded{Several retrieval architectures are evaluated on ZAG using different training datasets and Aero-Cities achieves the best R@1 in 49 out of the 54 resulting evaluations.}

\item We introduce GNV, an optional geographic reranking method applicable to different global descriptors. 
Without introducing additional image encoding process, the proposed method exploits geographic consistency among retrieved map patches such that ambiguous matches can be effectively excluded. 

\end{enumerate}

The remainder of this paper is organized as follows. 
Section~\ref{sec:related_work} reviews related methods and datasets. 
Section~\ref{sec:methodology} presents GeoDDLT framework, the Aero-Cities dataset, ZAG evaluation suite and GNV strategy. 
Section~\ref{sec:experiments} evaluates retrieval accuracy and efficiency, component contributions, training-resource transfer, and geographic reranking. 
Section~\ref{sec:conclusion} concludes the paper.

\section{Related Work}
\label{sec:related_work}

\subsection{Aerial-based VPR}
\label{sec:related_aerial_vpr}

Visual geo-localization has attracted substantial research interest because of its broad applications in autonomous systems \cite{lowry2015visual,toft2020long,zhang2021visual}. 
As a key component in visual geo-localization, VPR has progressed from aggregating hand-crafted local features or global image statistics \cite{cummins2008fab,jegou2010aggregating} to learning discriminative global representations. 
NetVLAD \cite{arandjelovic2016netvlad} and GeM \cite{radenovic2018fine} established widely used learnable aggregation frameworks. 
Subsequent methods improved place representation through large-scale supervision, place-specific partitions, and feature mixing \cite{berton2022rethinking,berton2023eigenplaces,ali2023mixvpr}. 
Visual foundation models offer transferable features learned from large image collections \cite{oquab2023dinov2}. 
AnyLoc \cite{keetha2023anyloc} demonstrates their utility without task-specific fine-tuning, while SALAD \cite{izquierdo2024optimal}, \GeoDDLTAdded{BoQ \cite{alibey2024boq}, and ImAge \cite{lu2025implicit} further develop global aggregation for place recognition.}
Unlike conventional ground-level localization, aerial-based VPR commonly uses geo-referenced satellite imagery as its map database \cite{moskalenko2025visual,he2024leveraging}. 
Besides the appearance difference between satellite imagery and aerial observations, platform motion introduces viewpoint and scale variations. 
RK-Net \cite{lin2022joint} jointly learns representations and keypoints, FOENet \cite{song2024unified} estimates fine-grained cross-view overlap, and Safe-Net \cite{lin2024self} addresses scale changes across flight heights. 
Soft Exemplar Highlighting \cite{guo2022soft} and Sample4Geo \cite{deuser2023sample4geo} improve cross-view metric learning through sample selection and hard-negative mining. 
\GeoDDLTAdded{\linelabel{ln:related:start}SDPL \cite{chen2024sdpl} learns spatial parts using dense partitions and fuses partitions with different centers to accommodate off-center targets.
Height-aware partition learning \cite{chen2024scale} uses known drone flight height to adjust partition sizes for cross-view scale alignment.
These spatial and height-conditioned partition strategies differ from DDLT, which learns separate soft landmark assignments at four transformer depths and composes their aggregated descriptors without requiring a flight-height input.\linelabel{ln:related:end}}

Although these methods have shown strong performance under their respective evaluation settings, transfer across diverse aerial domains remains an important assessment criterion.
\GeoDDLTAdded{Recent foundation-based VPR methods adopt different strategies for exploiting transformer depth.
Methods based on a single selected feature state fail to fully exploit complementary information across depths.
SciceVPR \cite{wan2026scicevpr} extracts the final four states of a frozen DINOv2 backbone and fuses their channel and spatial evidence before subsequent aggregation. 
Such fusion preserves information from multiple depths, but does not establish a separate landmark-assignment space for each depth.
DDLT instead maintains separate transport branches and combines their normalized descriptors only after aggregation.
Backbone adaptation and negative selection provide two further points of comparison. 
SALAD directly fine-tunes DINOv2 \cite{izquierdo2024optimal}, whereas CricaVPR and SelaVPR specialize frozen backbones through task-specific adapters \cite{lu2024cricavpr,lu2024towards}. 
ConAda directly adapts existing weight matrices while preserving their Frobenius norms. 
For mining strategy in training process, XBM \cite{wang2020crossbatch} enlarges the negative pool using embeddings from preceding mini-batches. 
BiRCM additionally conditions selection on place identity and source view, so that both aerial and satellite anchors receive different-place negatives from the opposite view, with supervision supplied to the corresponding DDLT depths.
}

Post-retrieval verification provides a complementary mechanism for resolving ambiguous candidates. Global
retrieval can be followed by local-feature matching, correlation verification, or geometric estimation
\cite{cao2020unifying,barbarani2023local,lee2022correlation,lu2024deep}, and UAV localization systems can
combine retrieval with subsequent map alignment \cite{he2024leveraging}. These stages require additional
correspondence or alignment computation. GNV uses the descriptor evidence and map coordinates of
retrieved candidates, allowing geographic consistency to be incorporated without additional image encoding.

\subsection{Aerial-based VPR Datasets}

With the development of aerial geo-localization, several datasets have been introduced to evaluate retrieval under different sensing and environmental conditions. 
University-1652 \cite{zheng2020university} pairs simulated drone views with satellite images centered on university buildings, while Game4Loc \cite{ji2025game4loc} supplies simulated cross-view data. 
VP-Air \cite{schleiss2022vpair} and ALTO \cite{cisneros2022alto} use downward-looking images collected along real flight trajectories. 
SUES-200 \cite{zhu2023sues} includes drone imagery at varying altitudes and orientations. 
DenseUAV \cite{dai2023vision} focuses on low-altitude urban scenes and densely samples adjacent views with overlapping regions. 
AerialVL \cite{he2024aerialvl} includes challenging low-texture farmland and forest scenes, and UAV-VisLoc \cite{xu2024uav} covers real flights over urban and natural environments.

These datasets provide complementary evaluation scenarios involving viewpoint differences, low-texture environments, and altitude variations. 
Their aerial--satellite training partitions, however, remain modest compared with large-scale resources used for ground-level or ground-to-satellite localization, such as GSV-Cities \cite{ali2022gsv} and CV-Cities \cite{huang2024cv}.
Aero-Cities addresses this training-resource gap by combining geographically aligned USGS aerial orthoimagery and Google Earth satellite imagery across diverse regions. 
ZAG complements Aero-Cities by serving as a standardized evaluation benchmark built from six existing aerial datasets. 
By unifying the test datasets and evaluation protocol, ZAG provides a common basis for measuring cross-dataset generalization and for fairly comparing the effects of different training sources and model designs across multiple target domains.

\section{Methodology}
\label{sec:methodology}

\begin{figure*}[!t]
    \centering
    \includegraphics[width=\linewidth]{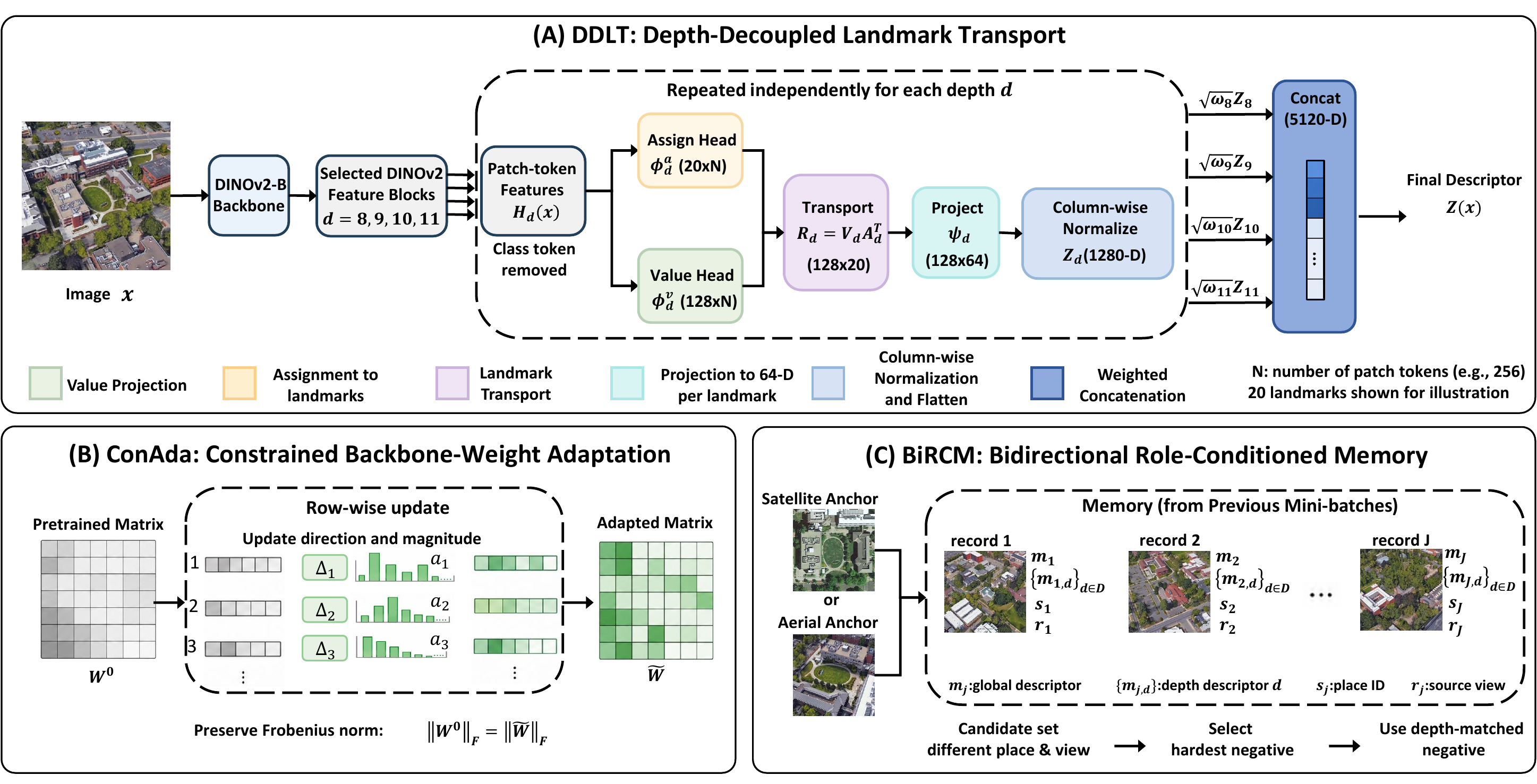}
    \vspace{-2.0ex}
    \caption{\GeoDDLTAdded{GeoDDLT architecture and key mechanisms.
    The upper DDLT path preserves four DINO depths on the same patch-token grid and sends them through independent landmark-transport partitions before exact square-root-weighted descriptor composition.
    In the lower training-only strip, ConAda preserves the Frobenius norm of each adapted DINOv2 weight matrix, while BiRCM selects hard cross-view negatives for per-depth supervision.
    When converting the trained model into its final inference form, each ConAda matrix is integrated into its corresponding DINOv2 layer, while the compact projections are folded into the branch transforms. BiRCM is discarded after training, yielding a single 5,120-D descriptor per image for direct FAISS retrieval.}
    }
    \vspace{0.5ex}
    \label{fig:geovpr_architecture}
\end{figure*}

\begin{GeoDDLTAddedBlock}
\subsection{GeoDDLT Framework}
\label{sec:geovpr_method}

\linelabel{ln:method:start}For aerial-based VPR, we propose GeoDDLT, which encodes an aerial query and each satellite database image into unit descriptors and performs retrieval by descriptor similarity.
GeoDDLT consists of three components:
(1) Depth-Decoupled Landmark Transport (DDLT), which constructs the deployable multi-depth representation,
(2) ConAda, which adapts selected DINOv2 backbone weights through constrained adaptation,
and (3) Bidirectional Role-Conditioned Memory (BiRCM), which provides cross-view hard negatives during training.
Figure~\ref{fig:geovpr_architecture} summarizes the overall framework, including the representation path, training strategies, and the exported encoder.\linelabel{ln:method:end}

\subsubsection{Depth-Decoupled Landmark Transport}
\label{sec:ddlt}

\linelabel{ln:ddlt:start}Let $\mathcal D=\{8,9,10,11\}$ denote the indices of the final four transformer blocks in the DINOv2-B backbone \cite{oquab2023dinov2}, with block indices starting from 0.
All image-dependent tensors below are written for a single image, so the batch dimension is omitted.
For an image $x$, $H_d(x)\in\mathbb R^{C\times N}$ denotes its feature matrix at depth $d$, where $C=768$ is the DINOv2-B token width and $N$ is the number of spatial patch tokens after excluding the class token.
With the $224\times224$ input used for GeoDDLT and a patch size of 14, $N=16\times16=256$.
Instead of merging $\{H_d\}_{d\in\mathcal D}$ before global aggregation, DDLT processes each depth in an independent landmark-transport branch.
Each branch first maps its patch tokens to value features and predicts their soft assignments to 20 retained landmarks.\linelabel{ln:ddlt:end}
These two operations are defined as
\begin{equation}
\begin{aligned}
V_d(x)&=\phi_d^v(H_d(x))\in\mathbb R^{128\times N},\\
A_d(x)&=\phi_d^a(H_d(x))\in\mathbb R_{\geq0}^{20\times N},
\end{aligned}
\label{eq:ddlt_maps}
\end{equation}
where $\phi_d^v(\cdot)$ is a two-layer value head that maps each patch token to a 128-dimensional feature.
The branch-specific assignment operator $\phi_d^a(\cdot)$ follows the transport formulation of SALAD \cite{izquierdo2024optimal}. Its $n$-th column contains the retained landmark-assignment coefficients for patch token $n$.
The value features are first aggregated according to these assignments to form a 128-D aggregated landmark matrix
\begin{equation}
R_d(x)=V_d(x)A_d(x)^{\mathsf T}\in\mathbb R^{128\times20}.
\label{eq:ddlt_rich_transport}
\end{equation}
For each branch, we use a separate projection $\psi_d(\cdot)$ to reduce the aggregated landmark representation to 64 dimensions,
\begin{equation}
T_d(x)=\psi_d(R_d(x))\in\mathbb R^{64\times20}.
\label{eq:ddlt_transport}
\end{equation}
Therefore, each of the 20 columns of $T_d(x)$ is a 64-dimensional landmark representation.
DDLT employs the transport head only as a branch-level aggregation operator, rather than using SALAD as a complete retrieval model.
It uses independent $\phi_d^v$, $\phi_d^a$, and $\psi_d$ operators at the four DINOv2 depths, and combines the branch descriptors only after depth-specific aggregation.

To express the depth-specific descriptor more compactly, we first define the normalization and vectorization operators used below.
For a nonzero vector $\mathbf v$, let $\mathcal N(\cdot)$ denote the $\ell_2$-normalization operator defined by
\begin{equation}
\mathcal N(\mathbf v)=\frac{\mathbf v}{\|\mathbf v\|_2}.
\label{eq:vector_normalization}
\end{equation}
For a matrix $B=[\mathbf b_1,\ldots,\mathbf b_{20}]\in\mathbb R^{64\times20}$ with nonzero columns, e.g., $T_d(x)$ in Eq.~\eqref{eq:ddlt_transport}, let $\mathcal N_c(\cdot)$ denote the column-wise normalization operator defined by
\begin{equation}
\mathcal N_c(B)=
[\mathcal N(\mathbf b_1),\ldots,\mathcal N(\mathbf b_{20})].
\label{eq:column_normalization}
\end{equation}
The operator $\operatorname{vec}(\cdot)$ stacks the columns of its matrix input in a fixed order.
For the matrix $B$ defined above,
\begin{equation}
\operatorname{vec}(B)=
\left[
\mathbf b_1^{\mathsf T},\ldots,\mathbf b_{20}^{\mathsf T}
\right]^{\mathsf T}
\in\mathbb R^{1280}.
\label{eq:vectorization_operator}
\end{equation}
For the exact identities below, we assume that the 20 columns of $T_d(x)$ are nonzero.
The unit branch descriptor is
\begin{equation}
\mathbf z_d(x)=\mathcal N\!\left[
\operatorname{vec}\!\left(
\mathcal N_c(T_d(x))
\right)\right]\in\mathbb R^{1280}.
\label{eq:ddlt_branch}
\end{equation}
Since the matrix processed by $\mathcal N_c$ has 64 channels and 20 landmarks, flattening the normalized matrix yields a 1,280-D descriptor before the final normalization.
Every branch therefore contributes a unit descriptor while retaining its own organization of patch-token evidence.

After constructing the four unit branch descriptors, GeoDDLT combines them into one representation for direct retrieval.
Let $\{\omega_d\}_{d\in\mathcal D}$ be fixed nonnegative branch weights satisfying $\sum_{d\in\mathcal D}\omega_d=1$.
The weighted branch descriptors are concatenated in increasing depth order as
\begin{equation}
\begin{aligned}
\overline{\mathbf z}(x)&=
\operatorname{concat}_{d=8}^{11}
\left(\sqrt{\omega_d}\,\mathbf z_d(x)\right)
\in\mathbb R^{5120},\\
\mathbf z(x)
&=\mathcal N(\overline{\mathbf z}(x))
\in\mathbb R^{5120}.
\end{aligned}
\label{eq:ddlt_compose}
\end{equation}
\linelabel{ln:composition:start}The concatenated descriptor stores the four branch descriptors in separate vector segments.
Because every $\mathbf z_d$ has unit norm and the branch weights sum to one, its squared norm is
\begin{equation}
\|\overline{\mathbf z}(x)\|_2^2
=\sum_{d\in\mathcal D}\omega_d
\|\mathbf z_d(x)\|_2^2
=\sum_{d\in\mathcal D}\omega_d
=1.
\label{eq:ddlt_unit_norm}
\end{equation}
Therefore, the final normalization in Eq.~\eqref{eq:ddlt_compose} does not change the concatenated descriptor, and $\mathbf z(x)=\overline{\mathbf z}(x)$.
When two final descriptors are compared, the segment from depth $d$ in one image is paired only with the segment from the same depth in the other image.
For any two images $x$ and $y$, the score between their composed descriptors $\mathbf z(x)$ and $\mathbf z(y)$ is
\begin{equation}
\mathbf z(x)^{\mathsf T}\mathbf z(y)    
=\sum_{d\in\mathcal D}\omega_d\,    
\mathbf z_d(x)^{\mathsf T}\mathbf z_d(y).
\label{eq:ddlt_similarity}
\end{equation}
Thus, DDLT retains the four depth-specific representations in separate descriptor segments while remaining compatible with standard single-descriptor inner-product retrieval.
The branch weights $\{\omega_d\}$ can be specified manually to control the contribution of each depth.\linelabel{ln:composition:end}

\subsubsection{ConAda Backbone-Weight Adaptation}
\label{sec:conada}

\linelabel{ln:conada:start}Existing VPR methods typically either freeze the pretrained backbone and optimize an external head or adapter, or directly fine-tune the backbone weights \cite{lu2024cricavpr,lu2024towards,izquierdo2024optimal}.
We index the DINOv2 blocks from 0 to 11.
DDLT constructs its four branch descriptors from the outputs of blocks 8--11, which remain unchanged under a frozen backbone.
A conventional full-fine-tuning strategy updates all parameters in blocks 7--11 without constraining individual weight matrices.
In contrast, ConAda adapts four existing matrices in each of these five blocks (20 matrices in total): the fused query--key--value projection, attention-output projection, and two MLP weight matrices.
Block~7 is included because its output propagates to block~8 and therefore affects all retained feature states.

ConAda enables the late DINOv2 features to specialize for aerial--satellite matching while preserving the overall scale of each adapted matrix.
Specifically, the Frobenius norm of each adapted matrix is constrained to match that of its pretrained counterpart.
This matrix-level constraint still allows individual rows to change direction and redistribute their magnitudes, providing task-specific flexibility while preserving the overall matrix scale.
Unlike adapter-based methods, ConAda directly modifies the backbone weights and introduces no additional inference-time branch.\linelabel{ln:conada:end}

Consider a pretrained matrix $W^0\in\mathbb R^{R_W\times C_W}$, where $R_W$ and $C_W$ are its row and column counts.
Let $\mathcal I_W=\{1,\ldots,R_W\}$ index its rows.
For \(k\in\mathcal I_W\), let \(\mathbf w_k^0\in\mathbb R^{C_W}\) denote the transpose of the \(k\)-th row of \(W^0\), i.e., $(\mathbf w_k^0)^{\mathsf T}=W^0_{k,:}$.
Assuming that every pretrained row is nonzero, its initial squared magnitude and the matrix-wide total are
\begin{equation}
e_k^0=\|\mathbf w_k^0\|_2^2>0,
\qquad
E=\sum_{k\in\mathcal I_W}e_k^0=\|W^0\|_F^2,
\label{eq:geofull_initial_energy}
\end{equation}
where $\|\cdot\|_F$ denotes the Frobenius norm.
For every row $k\in\mathcal I_W$, ConAda learns a row-update vector $\Delta_k\in\mathbb R^{C_W}$ and a row-scale logit $a_k\in\mathbb R$.
The former governs the row direction, while the latter controls the row's share of the matrix-wide squared magnitude.
Provided $\mathbf w_k^0+\Delta_k\ne\mathbf0$ for every $k\in\mathcal I_W$, the adapted squared magnitude and row $\widetilde{\mathbf w}_k\in\mathbb R^{C_W}$ are
\begin{equation}
\begin{aligned}
e_k&=
E\,
\frac{\exp(\log e_k^0+a_k)}
{\sum_{\ell\in\mathcal I_W}\exp(\log e_\ell^0+a_\ell)},\\
\widetilde{\mathbf w}_k&=\sqrt{e_k}\,
\frac{\mathbf w_k^0+\Delta_k}
{\|\mathbf w_k^0+\Delta_k\|_2}.
\end{aligned}
\label{eq:geofull_rows}
\end{equation}
Stacking $\widetilde{\mathbf w}_k^{\mathsf T}$ as rows forms
$\widetilde W\in\mathbb R^{R_W\times C_W}$.
The normalized squared row magnitudes lie in the interior of a simplex,
\begin{equation}
\frac{e_k}{E}>0,
\qquad
\sum_{k\in\mathcal I_W}\frac{e_k}{E}=1.
\label{eq:geofull_simplex}
\end{equation}
Consequently, the adapted matrix preserves the total squared magnitude of the pretrained matrix,
\begin{equation}
\begin{aligned}
\|\widetilde W\|_F^2
&=\sum_{k\in\mathcal I_W}
\|\widetilde{\mathbf w}_k\|_2^2\\
&=\sum_{k\in\mathcal I_W}e_k
=E
=\|W^0\|_F^2.
\end{aligned}
\label{eq:geofull_energy}
\end{equation}
The initialization recovers the pretrained matrix exactly,
\begin{equation}
\Delta_k=\mathbf0,\quad a_k=0
\quad\Longrightarrow\quad
e_k=e_k^0,\quad \widetilde W=W^0.
\label{eq:geofull_initialization}
\end{equation}
Equation~\eqref{eq:geofull_rows} separates each row update into a direction change and a learnable allocation of squared row magnitude.
The learned allocation can increase the squared magnitude of some rows and decrease that of others.
Equation~\eqref{eq:geofull_energy} keeps their sum equal to the pretrained value.
The explicit matrix-wide invariant is therefore the Frobenius norm.
Individual row directions and positive squared row magnitudes remain learnable.
Because $\widetilde W$ has the same shape and role as $W^0$, its final value can be stored directly in the corresponding backbone layer after training.
The auxiliary variables $\Delta_k$ and $a_k$ are no longer needed, so the exported encoder requires neither an adapter branch nor additional matrix operations.

\begin{algorithm}[t]
\caption{Training and Export of GeoDDLT}
\label{alg:geoddlt}
\SetKwFor{ForEach}{for each}{do}{end for}
\KwIn{Training set $\mathcal X_{\mathrm{tr}}=\{(x_i,s_i,r_i)\}_{i=1}^{N_{\mathrm{tr}}}$, where $s_i$ is the place identity and $r_i\in\{\mathrm{aer},\mathrm{sat}\}$ is the source-view label; depths $\mathcal D=\{8,9,10,11\}$; fixed weights $\{\omega_d\}_{d\in\mathcal D}$ with $\omega_d\geq0$ and $\sum_{d\in\mathcal D}\omega_d=1$;}
\KwOut{Exported encoder and one descriptor $\mathbf z(x)\in\mathbb R^{5120}$ per image;}
Initialize the DDLT branches, set $\Delta_k=\mathbf0$ and $a_k=0$ in every ConAda matrix, and set $\mathcal M\leftarrow[]$\;
\ForEach{mini-batch $\mathcal B\subset\mathcal X_{\mathrm{tr}}$}{
    \ForEach{$(x_i,s_i,r_i)\in\mathcal B$}{
        Compute $\{\mathbf z_{i,d}\}_{d\in\mathcal D}$ and $\mathbf z_i$ using Eqs.~\eqref{eq:ddlt_maps}, \eqref{eq:ddlt_rich_transport}, \eqref{eq:ddlt_transport}, \eqref{eq:ddlt_branch}, and \eqref{eq:ddlt_compose}\;
    }
    Apply the MS online miner to the final and depth-specific descriptors in $\mathcal B$\;
    \ForEach{anchor $(x_i,s_i,r_i)\in\mathcal B$}{
        Form $\mathcal Q_i$ using Eq.~\eqref{eq:bircm_candidates}\;
        \If{$\mathcal Q_i\neq\varnothing$}{
            Select $j_i^-$ using Eq.~\eqref{eq:bircm_selection} and use $\{\mathbf m_{j_i^-,d}\}_{d\in\mathcal D}$ as depth-matched hard negatives\;
        }
    }
    Update the DDLT and ConAda parameters using the global, depth-specific, and BiRCM objectives\;
    Update $\mathcal M$ with stop-gradient copies of the current descriptors and labels while maintaining a maximum size of $K_M$\;
}
Evaluate and store each final ConAda matrix, and merge each $\psi_d$ into its equivalent exported branch transform\;
Discard $\mathcal M$ and retrieve with one $\mathbf z(x)$ per image.
\end{algorithm}

\subsubsection{BiRCM Depth-Specific Supervision}
\label{sec:bircm}
A conventional VPR training scheme usually applies metric-learning loss and hard-negative mining only to the final image descriptor.
In DDLT, this is instead obtained by concatenating four depth-specific branch descriptors.
Without branch-level supervision, the individual landmark-transport spaces are optimized only indirectly through the final descriptor, which may weaken their discriminative ability.
We therefore apply Multi-Similarity (MS) loss with its online miner \cite{wang2019multi} to the final descriptor and introduce an auxiliary MS loss for each depth-specific descriptor $\mathbf z_d$.

\linelabel{ln:bircm:start}Besides branch-level supervision, effective cross-view hard negatives are important for aerial--satellite retrieval.
In-batch mining, however, can only access negatives within the current mini-batch.
To enlarge the negative pool while maintaining cross-view constraints, we propose Bidirectional Role-Conditioned Memory (BiRCM), following the cross-batch memory principle of XBM \cite{wang2020crossbatch}.
BiRCM is a training-only memory bank that stores descriptors from preceding mini-batches together with place and source-view labels.
Here, \emph{role} denotes the source view of an image (aerial or satellite), rather than a fixed query or database status, and \emph{bidirectional} indicates that both views can serve as anchors for cross-view negative mining.
The stored descriptors are treated as fixed values during reuse and receive no gradients.\linelabel{ln:bircm:end}

Let $K_M$ denote the memory capacity, and suppose that the memory currently contains $N_M$ stored records, where $0\leq N_M\leq K_M$.
Each record corresponds to an encoded training sample from a preceding mini-batch.
Indexing the records by $j$, we write the memory as the ordered list
\[
\mathcal M=
\left[
\left(\mathbf m_j,\{\mathbf m_{j,d}\}_{d\in\mathcal D},s_j,r_j\right)
\right]_{j=1}^{N_M}.
\]
When $N_M=0$, the memory bank $\mathcal M$ is empty.
For each stored record ($j$), $\mathbf m_j\in\mathbb R^{5120}$ is its unit-normalized final descriptor, while $\mathbf m_{j,d}\in\mathbb R^{1280}$ denotes the corresponding unit-normalized descriptor at depth $d$.
The symbol $s_j$ is its place label, while $r_j\in\{\mathrm{aer},\mathrm{sat}\}$ indicates whether it is an aerial or satellite observation.
For a current anchor image $x_i$ with place label $s_i$ and source-view label $r_i\in\{\mathrm{aer},\mathrm{sat}\}$, let
$\mathbf z_i=\mathbf z(x_i)$ and
$\mathbf z_{i,d}=\mathbf z_d(x_i)$ for $d\in\mathcal D$.
Only stored records from a different place and the other source view are considered as cross-batch negatives.
Their record numbers form the candidate set
\begin{equation}
\mathcal Q_i=
\left\{
j\in\{1,\ldots,N_M\}
\mid s_j\ne s_i,\ r_j\ne r_i
\right\}.
\label{eq:bircm_candidates}
\end{equation}
When $N_M=0$, $\mathcal Q_i=\varnothing$.
For an aerial anchor, $\mathcal Q_i$ therefore contains only satellite samples from other places.
For a satellite anchor, it contains only aerial samples from other places.
If $\mathcal Q_i$ is nonempty, BiRCM selects the stored record with the highest similarity to the anchor:
\begin{equation}
j_i^-\in\arg\max_{j\in\mathcal Q_i}
\mathbf z_i^{\mathsf T}\mathbf m_j.
\label{eq:bircm_selection}
\end{equation}
Here, $j_i^-$ denotes the selected hard-negative index.
Its depth-matched descriptors $\{\mathbf m_{j_i^-,d}\}_{d\in\mathcal D}$ are used as hard negatives for the corresponding depth-specific MS losses.
Since both aerial and satellite samples can serve as anchors, BiRCM performs cross-view mining in both directions.
After mining, the current descriptors and labels are appended to the memory for subsequent mini-batches, while the memory is discarded before retrieval.

Algorithm~\ref{alg:geoddlt} provides the complete training and export procedure of GeoDDLT.
During training, GeoDDLT combines a global MS objective, depth-specific MS objectives, and the BiRCM cross-view hard-negative supervision.
The resulting gradients jointly optimize the DDLT branches and the ConAda parameters.
The global descriptor defines the retrieval objective, while branch-level supervision and BiRCM enforce discriminative depth-specific landmark-transport spaces across aerial and satellite views.
When converting the trained model into the final inference form, the DDLT projection transforms are folded into equivalent operations that produce the same $T_d(x)$ as Eq.~\eqref{eq:ddlt_transport}.
The effective ConAda weights are then stored directly in the corresponding DINOv2 layers, and the BiRCM memory is discarded.
The exported encoder therefore performs retrieval without any additional adapter branch or training-time memory module.
\end{GeoDDLTAddedBlock}

\subsection{Aero-Cities Dataset and ZAG Benchmark}
\label{sec:aero_cities_dataset}

\begin{figure}[t]
    \centering
    \subfloat[Distribution of images across the selected urban (blue) and rural (green) regions.\label{fig:dataset_distribution}]{%
        \includegraphics[width=\linewidth]{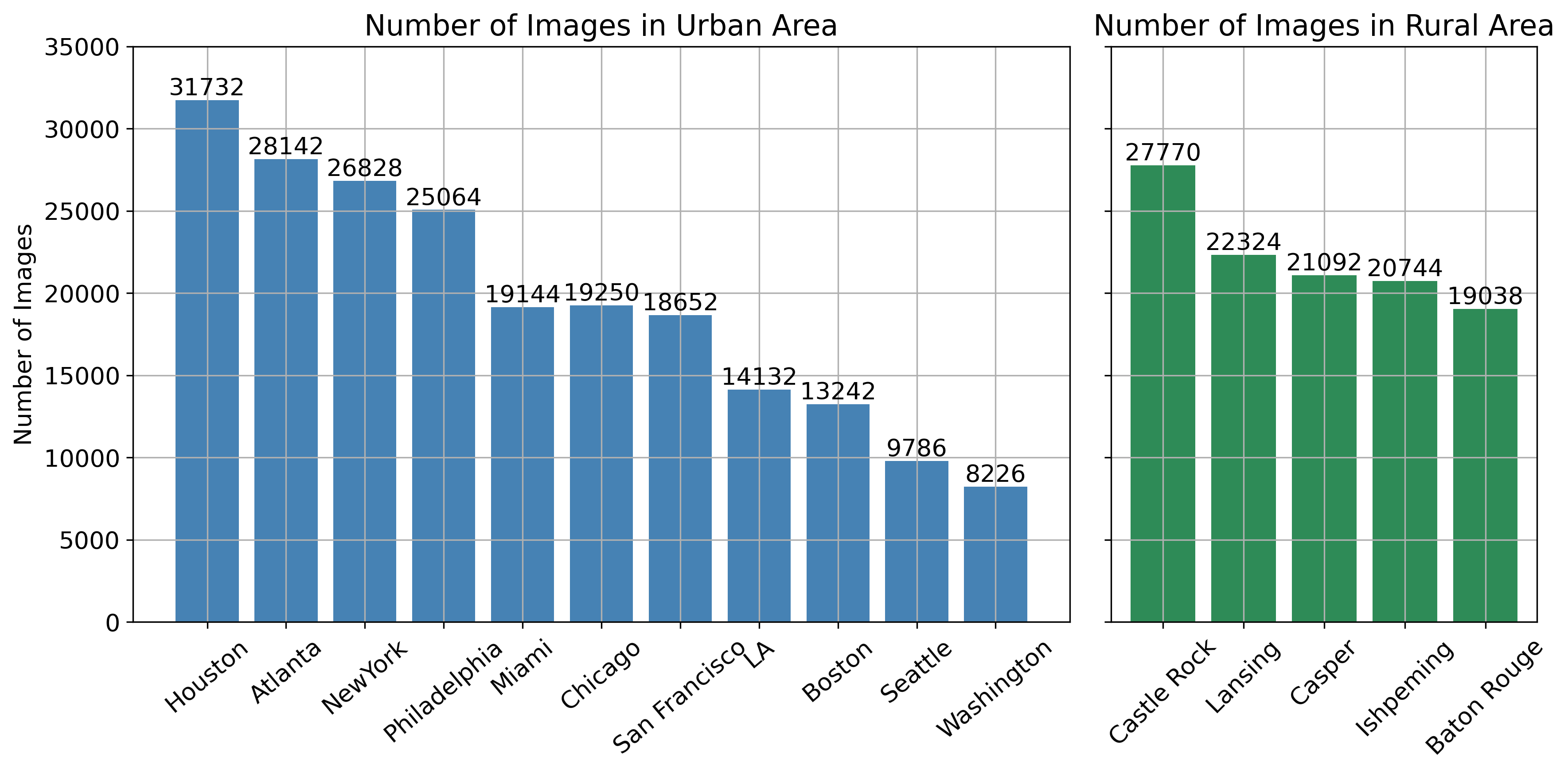}}
    \\[0.5ex]
    \subfloat[Aligned observations from urban and natural environments.\label{fig:dataset_samples}]{%
        \includegraphics[width=\linewidth]{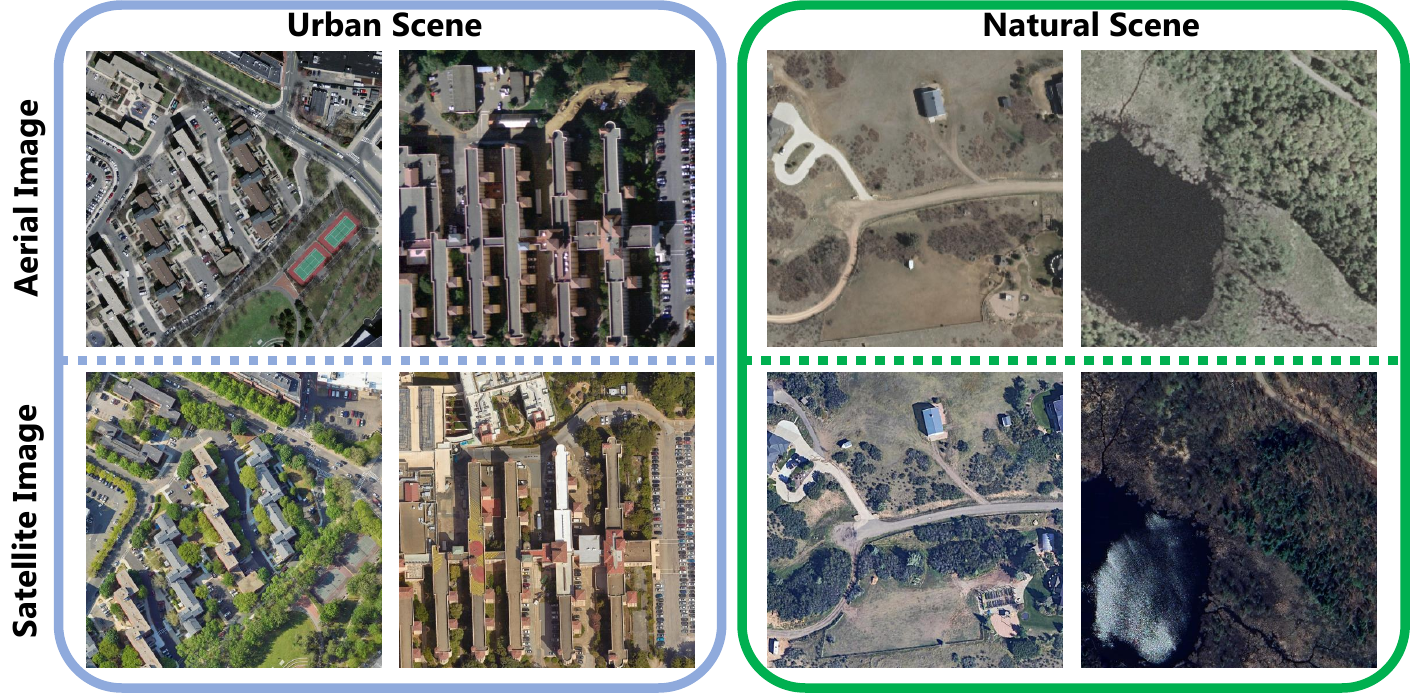}}
    \caption{Overview of Aero-Cities. (a) Regional sample distribution.
    (b) Each column shows a USGS aerial image above its Google Earth satellite counterpart.}
    \label{fig:dataset_overview}
    \vspace{-2.0ex}
\end{figure}

\begin{table}[t]
\centering
\caption{Comparison of Aero-Cities with existing aerial-based VPR datasets.}
\label{tab:datasets_comparison}
\scriptsize
\setlength{\tabcolsep}{1.8pt}
\renewcommand{\arraystretch}{1.30}
\resizebox{\columnwidth}{!}{%
\begin{tabular}{@{}lcccccc@{}}
\toprule
\textbf{Dataset} & \textbf{Size} & \textbf{Scene} & \textbf{Source} & \textbf{GPS} & \textbf{Ext.} & \textbf{Ortho.} \\
\midrule
University-1652 \cite{zheng2020university} & 37k  & Urban   & Google Earth & \ding{55} & \ding{51} & \ding{55} \\
SUES-200 \cite{zhu2023sues}                & 24k  & Urban   & Real scenes  & \ding{55} & \ding{55} & \ding{55} \\
DenseUAV \cite{dai2023vision}              & 18k  & Urban   & Real scenes  & \ding{51} & \ding{55} & \ding{55} \\
UAV-VisLoc \cite{xu2024uav}                & 6k   & Diverse & Real scenes  & \ding{51} & \ding{55} & \ding{55} \\
Game4Loc \cite{ji2025game4loc}             & 33k  & Diverse & Simulation   & \ding{51} & \ding{51} & \ding{55} \\
\textbf{Aero-Cities (ours)}                 & \textbf{325k} & Diverse & Google Earth/USGS & \ding{51} & \ding{51} & \ding{51} \\
\bottomrule
\end{tabular}}
\end{table}

\subsubsection{Data Generation}
\label{sec:data_generation}

\linelabel{ln:data:start}Following the use of Google Earth imagery in aerial geo-localization \cite{zheng2020university}, we collect satellite maps as one source of paired observations. 
For the corresponding aerial images, we select High Resolution Orthoimagery (HRO) provided by the United States Geological Survey (USGS)\footnote{\url{https://earthexplorer.usgs.gov/}}. 
HRO consists of aerial photographs geometrically corrected through orthorectification. 
Combining these aerial photographs with satellite imagery provides complementary image sources and spatially aligned observations for learning aerial--satellite representations.

We select 16 regions across the United States that encompass urban and rural environments. 
For each region, we collect geographically corresponding Google Earth and HRO imagery, maintaining consistent geographic coverage between the two sources. 
The aggregated data span approximately 500~\si{km^2}. 
We perform randomized cropping with variable window sizes and use corresponding geographic footprints to construct aligned aerial--satellite samples. 
All image patches are north-aligned and resized to a common resolution of $512\times512$ pixels. 
The resulting Aero-Cities dataset contains more than 325,000 aligned aerial--satellite images.\linelabel{ln:data:end}

Figure~\ref{fig:dataset_overview}(a) presents the distribution of samples across the selected regions, and Fig.~\ref{fig:dataset_overview}(b) illustrates paired observations from urban and natural environments.
\linelabel{ln:data-table:start}For clarity, the dataset attributes used in the table are defined as follows.
Table~\ref{tab:datasets_comparison} compares Aero-Cities with existing aerial-based VPR training resources.
GPS indicates the availability of image-level geographic coordinates, Ext. indicates whether the dataset can be expanded through its original acquisition pipeline, and Ortho. indicates the inclusion of orthorectified aerial imagery.
These comparisons highlight that Aero-Cities not only provides broader geographic coverage and richer source diversity, but also offers better extensibility than existing resources.
The orthorectified training pairs also provide scalable cross-source supervision.\linelabel{ln:data-table:end}

\subsubsection{Place Labels and Training Supervision}
\label{sec:dataset_representation_learning}

Aerial-based VPR methods typically follow a backbone-plus-aggregation architecture. 
\GeoDDLTAdded{We use Aero-Cities to train GeoDDLT and representative CNN- and transformer-based retrieval models under the experimental framework described in Section~\ref{sec:experiment_setup}.} 
\linelabel{ln:labels:start}Following place-based metric learning \cite{berton2022rethinking,wang2019multi}, each geographically aligned aerial--satellite pair defines a place identity. 
The paired observations provide positive supervision, while samples with different identities are treated as negatives by the training procedure. 
Corresponding geographic crops establish the pair alignment before model-specific training augmentations are applied.\linelabel{ln:labels:end} 
\GeoDDLTAdded{For GeoDDLT, each sample additionally carries an aerial or satellite source-view label, which is used by BiRCM to select cross-view negatives.}
Multi-Similarity (MS) loss and its online miner \cite{wang2019multi} select informative samples within each mini-batch. 
\GeoDDLTAdded{GeoDDLT further applies depth-specific supervision and BiRCM as described in Section~\ref{sec:geovpr_method}.}

\subsubsection{ZAG Evaluation Suite}
\label{sec:zag_benchmark}

Most aerial-based VPR benchmarks train and evaluate methods within a particular data source or scenario. 
However, the evaluation datasets should contain real-flight and viewpoint variations that are absent from the aligned training data, enabling a more realistic assessment of cross-dataset generalization.
We therefore introduce ZAG (Zero-shot Aerial-based Geo-localization), which integrates six publicly available datasets spanning real-world imagery and simulated resources: University-1652 \cite{zheng2020university}, VP-Air \cite{schleiss2022vpair}, ALTO \cite{cisneros2022alto}, SUES-200 \cite{zhu2023sues}, AerialVL \cite{he2024aerialvl}, and DenseUAV \cite{dai2023vision}. 
They are abbreviated as UNI, VPA, ALT, SUE, AER, and DEN, respectively.

\linelabel{ln:zag:start}The ZAG construction uses the $\mathrm{Query}_{\mathrm{drone}}$ and $\mathrm{Query}_{\mathrm{satellite}}$ subsets of University-1652, excludes the additional distractor images from VP-Air, and uses the available training partition of ALTO for evaluation. 
SUES-200 is evaluated across its available altitudes, with
altitude-stratified results reported separately when needed. 
For AerialVL, only the VPR-specific data are retained, and DenseUAV uses its testing subset. 
Each domain retains its dataset-specific positive-match
definition rather than being reduced to one common physical-distance threshold.
\GeoDDLTAdded{For University-1652, SUES-200, and DenseUAV, query and database images are considered positive when they share the same annotated place. For VP-Air, the three associated frames of each sequence are treated as positives. For ALTO and AerialVL, positives are defined using coordinate tolerances of 100 m and 50 m, respectively.
The Aero-Cities training regions are geographically disjoint from the locations represented in all six ZAG domains, so no training place appears in the evaluation suite.
These criteria follow the annotations and spatial support of the source benchmarks, are fixed before evaluation, and are applied identically to all methods.
Supplementary Sec.~II-B provides the detailed protocol.\linelabel{ln:zag:end}}
Table~\ref{tab:benchmark_datasets_comparison} records the query/database sizes, positive definitions and challenges of this construction.
\GeoDDLTAdded{\linelabel{ln:selection-overview:start}ZAG-1200 is a compact development subset containing 200 matched query--database places from each domain.
It is used only for checkpoint selection. Final recall is evaluated on the complete six-domain ZAG sets.
Supplementary Sec.~II-B provides additional evaluation details.\linelabel{ln:selection-overview:end}}

\begin{table}[!t]
\centering
\footnotesize
\caption{Datasets used to construct ZAG. $N_{\mathrm{Qr}}$ and $N_{\mathrm{Db}}$ denote the numbers of query and database images.}
\label{tab:benchmark_datasets_comparison}
\renewcommand{\arraystretch}{1.2}
\setlength{\tabcolsep}{3.0pt}
\resizebox{\columnwidth}{!}{%
\begin{tabular}{@{}lcccc@{}}
\toprule
\textbf{Dataset} & \textbf{Acronym} & $N_{\mathrm{Qr}}/N_{\mathrm{Db}}$ & \makecell{\textbf{Positive}\\\textbf{definition}} & \textbf{Challenge}\\
\midrule
University-1652~\cite{zheng2020university} & UNI & 37855 / 701 & Same place & Multi-viewpoint\\
VP-Air~\cite{schleiss2022vpair} & VPA & 2706 / 12706 & 3 frames & Long distance\\
ALTO~\cite{cisneros2022alto} & ALT & 10436 / 2853 & 100~\si{m} & Long distance\\
SUES-200~\cite{zhu2023sues} & SUE & 40000 / 200 & Same place & Multi-altitude\\
AerialVL~\cite{he2024aerialvl} & AER & 18361 / 14096 & 50~\si{m} & Low texture\\
DenseUAV~\cite{dai2023vision} & DEN & 2331 / 4662 & Same place & Multi-altitude\\
\bottomrule
\end{tabular}}
\end{table}

\subsection{Geographic Neighbors Verification}
\label{sec:gnv_method}

\begin{figure}[b]
    \centering
     \vspace{-1.0ex}
    \includegraphics[width=0.9\linewidth]{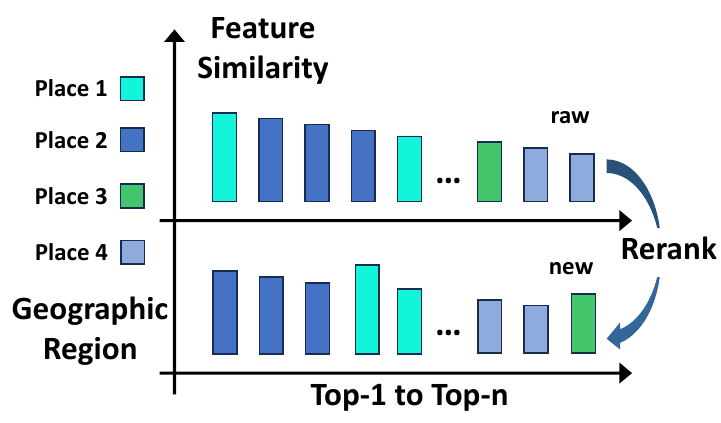}
    \vspace{-1.0ex}
    \caption{Geographic Neighbors Verification. Candidates are reranked by descriptor evidence from nearby retrieved map patches.}
    \label{fig:GNV_flowchart}
\end{figure}

For aerial geo-localization, the highest-scoring map patch provides a coarse location for subsequent alignment or local-feature matching \cite{he2024leveraging}. 
A visually similar distractor can therefore reduce downstream localization accuracy even when a correct candidate appears slightly lower in the retrieved list.
Geometric verification is a common way to identify correct matches from local correspondences \cite{cao2020unifying,barbarani2023local,lee2022correlation,lu2024deep}, but it requires additional matching and estimation. 
We introduce Geographic Neighbors Verification (GNV) as a lightweight alternative that uses the geographic information already associated with retrieved map patches, without additional image encoding.

\linelabel{ln:gnv-method:start}In a densely sampled geo-referenced database, adjacent map patches frequently occur together among the top-ranked retrieval results. 
GNV uses this spatial agreement as supporting evidence: a candidate retains its own descriptor evidence and can receive additional support from nearby retrieved patches. 
This produces an optional reranking procedure applicable to different global descriptors. 
It is evaluated separately from
the base single-descriptor retrieval results because its usefulness depends on the available candidate set
and the spatial coverage of the database.\linelabel{ln:gnv-method:end}

For a query $q$, let $\mathbf z_q\in\mathbb R^{D_z}$ be its unit descriptor, where $D_z$ denotes the descriptor dimension, and let $K\in\mathbb N_{>0}$ be the number of top-ranked database candidates.
Let
\begin{equation}
\mathcal C_q=
\left[(\mathbf z_j,\mathbf u_j)\right]_{j=1}^{K}
\label{eq:gnv_candidate_list}
\end{equation}
be the ordered top-$K$ list, where $j$ is the initial retrieval rank, $\mathbf z_j\in\mathbb R^{D_z}$ is a unit database descriptor, and $\mathbf u_j\in\mathbb R^2$ is its patch-center coordinate.
All candidates use the same two-dimensional geographic coordinate system, and the geographic distances below are evaluated consistently within that system.
GNV first converts the squared descriptor distances returned by exact L2 retrieval into normalized retrieval evidence $p_j$ for $j\in\{1,\ldots,K\}$,
\par
\begin{dmath}
\label{eq:sp_dis}
    p_j =
    \frac{\exp\left(-\|\mathbf z_j-\mathbf z_q\|_2^2\right)}
    {\sum_{\ell=1}^{K}\exp\left(-\|\mathbf z_\ell-\mathbf z_q\|_2^2\right)}.
\end{dmath}
Because the descriptors are unit normalized, $\|\mathbf z_j-\mathbf z_q\|_2^2=2-2\mathbf z_q^{\mathsf T}\mathbf z_j$.
Therefore, $p_j$ preserves the ordering induced by the initial descriptor similarity.
For each candidate $j$, we define its geographic neighborhood as the other top-$K$ candidates whose map-coordinate distance from $j$ does not exceed a radius $\rho>0$:
\begin{equation}
\mathcal G_j=
\left\{
\ell\in\{1,\ldots,K\}\setminus\{j\}
\;\middle|\;
\|\mathbf u_\ell-\mathbf u_j\|_2\leq\rho
\right\}.
\label{eq:gnv_neighbor_set}
\end{equation}
Here, $j$ denotes the current candidate in the top-$K$ retrieval results, while $\ell$ denotes another retrieved candidate. 
A candidate $\ell$ is included in $\mathcal G_j$ if its geographic distance to candidate $j$ is no larger than $\rho$. 
Therefore, $\mathcal G_j$ contains the neighboring retrieved candidates around $j$ in geographic space.
For $\ell\in\mathcal G_j$, let $h_{j\ell}=\|\mathbf u_j-\mathbf u_\ell\|_2$ denote the geographic separation between candidates $j$ and $\ell$.
For each candidate $j\in\{1,\ldots,K\}$, the GNV score is defined as
\par
\begin{dmath}
\label{eq:gene_score}
g_j
=
w_1 p_j
+
w_2
\sum_{\ell\in\mathcal G_j}
p_\ell
\exp\left(-w_3 h_{j\ell}\right),
\end{dmath}
where $w_1$ weights the candidate's own retrieval score, $w_2$ weights the support from neighboring candidates, and $w_3$ controls how rapidly this support decreases with geographic distance.
A candidate must therefore retain its own visual evidence, but it can be promoted when other highly ranked patches occur nearby.
Figure~\ref{fig:GNV_flowchart} illustrates this procedure, and Algorithm~\ref{alg:gnv} gives the complete reranking steps.
GNV uses only the descriptors and coordinates of the top-$K$ candidates, requiring $\mathcal O(K^2)$ coordinate comparisons without additional image encoding or local-feature storage.

\begin{algorithm}[t]
\caption{GNV Reranking}
\label{alg:gnv}
\KwIn{Query descriptor $\mathbf z_q$; ordered candidates $\mathcal C_q=[(\mathbf z_j,\mathbf u_j)]_{j=1}^{K}$; radius $\rho>0$; weights $w_1>0$, $w_2\geq0$, and $w_3>0$;}
\KwOut{Top-ranked database coordinate $\mathbf u_{j^\ast}$ after reranking;}
Compute $d_j=\|\mathbf z_j-\mathbf z_q\|_2^2$ for every candidate $j\in\{1,\ldots,K\}$\;
Normalize $\{d_j\}_{j=1}^{K}$ into retrieval evidence $\{p_j\}_{j=1}^{K}$ using Eq.~\eqref{eq:sp_dis}\;
\For{$j\gets1$ \KwTo $K$}{
    Form the geographic neighbor set $\mathcal G_j$ using Eq.~\eqref{eq:gnv_neighbor_set}\;
    Initialize $g_j\leftarrow w_1p_j$\;
    \ForEach{$\ell\in\mathcal G_j$}{
        Compute $h_{j\ell}=\|\mathbf u_j-\mathbf u_\ell\|_2$\;
        Update $g_j\leftarrow g_j+w_2p_\ell\exp(-w_3h_{j\ell})$\;
    }
}
Choose $j^\ast\in\arg\max_{j\in\{1,\ldots,K\}}g_j$\;
\Return {$\mathbf u_{j^\ast}$}\;
\end{algorithm}

\section{Experiments}
\label{sec:experiments}

\GeoDDLTAdded{This section evaluates GeoDDLT under a fixed single-descriptor retrieval setting, examines optional database augmentation under altitude changes, analyzes component and depth design, and then studies training-resource transfer and geographic reranking.}

\subsection{Experiment Setup}
\label{sec:experiment_setup}

\GeoDDLTAdded{We evaluate GeoDDLT and eight representative retrieval architectures: GeM \cite{radenovic2018fine}, CosPlace
\cite{berton2022rethinking}, MixVPR \cite{ali2023mixvpr}, CricaVPR \cite{lu2024cricavpr}, SALAD
\cite{izquierdo2024optimal}, BoQ \cite{alibey2024boq}, ImAge \cite{lu2025implicit}, and SciceVPR
\cite{wan2026scicevpr}.} The convolutional methods use ResNet-50, while the transformer methods use DINOv2
ViT-B/14. The first three ResNet-50 stages are frozen during training. SALAD makes the final four DINOv2
blocks trainable, whereas CricaVPR freezes the pretrained backbone and optimizes its distributed MulConv
adapters. \GeoDDLTAdded{GeoDDLT follows the backbone-adaptation procedure described in Section~\ref{sec:geovpr_method}.}
Each method otherwise retains its published input size, learning rate, and optimizer.

During training, inputs are resized to each model's required resolution. In addition to standard image
augmentation, we apply independently sampled random rotations over $[0^\circ,360^\circ)$. We adopt the MS
loss and online-miner settings used in MixVPR \cite{ali2023mixvpr}, \GeoDDLTAdded{with the additional depth-specific and
BiRCM objectives for GeoDDLT.} The implementation uses PyTorch Lightning. \GeoDDLTAdded{All reported encoding-efficiency
measurements use one RTX 5090. Unless explicitly identified as augmented or reranked, each image is
independently encoded into one global descriptor and retrieval uses direct nearest-neighbor search without
test-time transformations or GNV.}

\begin{GeoDDLTAddedBlock}
\linelabel{ln:selection:start}For the main method comparison, all models are trained on Aero-Cities without using ZAG images for gradient-based optimization.
The same ZAG-1200 development subset is used only to select one checkpoint per method by R@1, while R@5 is considered only when multiple checkpoints achieve the same R@1. The selected checkpoint is then evaluated on the complete six-domain ZAG sets.\linelabel{ln:selection:end}
\end{GeoDDLTAddedBlock}

\begin{table*}[t]
\centering
\scriptsize
\caption{\GeoDDLTAdded{Accuracy and computational efficiency across methods under the common training and evaluation protocol in Section IV-A. R@1 and R@5 are unweighted means over the complete six-domain ZAG sets. Encoding latency, batch-64 throughput, and incremental peak memory are measured on one RTX 5090. Search uses exact CPU FAISS retrieval.}}
\label{tab:all_methods_efficiency}
\renewcommand{\arraystretch}{1.12}
\setlength{\tabcolsep}{3.0pt}
\resizebox{0.96\textwidth}{!}{%
\begin{tabular}{lcc@{\hspace{10pt}}cc@{\hspace{10pt}}ccccc}
\toprule
\textbf{Method} & \textbf{Input (px)} & \textbf{Dim.} & \textbf{R@1} & \textbf{R@5} & \textbf{GFLOPs/img} & \shortstack{\textbf{Latency}\\\textbf{$B{=}1$ (ms/img)}} & \shortstack{\textbf{Throughput}\\\textbf{$B{=}64$ (img/s)}} & \shortstack{\textbf{Peak mem.}\\\textbf{$B{=}64$ (GiB)}} & \shortstack{\textbf{Search}\\\textbf{(ms/query)}} \\
\midrule
\multicolumn{10}{c}{\textit{Average R@1 below 70\%}} \\
\midrule
GeM & 256 & \textbf{1,024} & 20.14 & 34.69 & \textbf{8.563} & \textbf{4.010} & \textbf{5,912.69} & 0.485 & \textbf{0.171} \\
CosPlace & 256 & 2,048 & 49.25 & 69.54 & 10.685 & 5.095 & 5,183.89 & 0.485 & 0.251 \\
MixVPR & 320 & 4,096 & 26.31 & 42.18 & 16.843 & 4.564 & 3,164.60 & 0.758 & 0.520 \\
CricaVPR & 224 & 10,752 & 62.73 & 79.49 & 51.316 & 16.477 & 59.01 & \textbf{0.049} & 1.482 \\
\midrule
\multicolumn{10}{c}{\textit{Average R@1 above 70\%}} \\
\midrule
SALAD & 224 & 8,448 & 86.05 & 94.05 & 46.776 & 5.885 & 2,430.10 & 1.335 & 1.016 \\
BoQ & 224 & 12,288 & 82.46 & 91.86 & 50.289 & 5.131 & 2,450.56 & 0.365 & 1.681 \\
ImAge & 224 & 6,144 & 86.06 & 93.77 & 47.583 & 4.901 & 1,785.84 & 0.751 & 0.765 \\
SciceVPR & 224 & 4,096 & 79.86 & 91.44 & 48.175 & 6.298 & 1,671.39 & 0.792 & 0.663 \\
GeoDDLT & 224 & 5,120 & \textbf{90.02} & \textbf{95.88} & 47.599 & 7.637 & 2,283.57 & 0.553 & 0.696 \\
\bottomrule
\end{tabular}}
\end{table*}

Recall@K (R@K) is the proportion of query images with a correct match among the top-K retrieved candidates.
Positive matches are defined according to the corresponding ZAG domain. The six-domain result is the
unweighted mean of the six domain-level recalls, characterizing cross-benchmark retrieval performance rather
than a common physical localization-error threshold. \GeoDDLTAdded{Encoding latency, batch throughput, peak memory, and
exact CPU FAISS search latency are reported separately.}

\begin{GeoDDLTAddedBlock}
\subsection{Accuracy and Efficiency Across Methods}
\label{sec:geovpr_result}

\linelabel{ln:accuracy:start}Tables~\ref{tab:all_methods_efficiency} and~\ref{tab:retrained_methods_zag_r1_r5} report retrieval quality
and deployment cost for the evaluated methods. GeoDDLT achieves the highest reported six-domain mean R@1/R@5
of 90.03/95.88 and ranks first in R@1 on all six target domains. It produces a 5,120-D descriptor, which is
smaller than those of SALAD, BoQ, and ImAge, and supports efficient exact CPU search. Its computational
scale is close to that of ImAge, at 47.599 versus 47.583 GFLOPs per image. Relative to ImAge, its descriptor
dimensionality, search latency, and incremental batch-64 peak memory are reduced by 16.7\%, 9.0\%, and
26.4\%, respectively. Relative to SALAD, the corresponding reductions are 39.4\%, 31.5\%, and 58.6\%. These
results characterize a practical trade-off between retrieval quality, descriptor storage, and deployment
cost.

\begin{table}[t]
\centering
\small
\caption{\GeoDDLTAdded{Per-domain recall (\%) of nine retrieval methods retrained on Aero-Cities and evaluated without target-domain fine-tuning. Bold marks the best result in each domain.}}
\label{tab:retrained_methods_zag_r1_r5}
\renewcommand{\arraystretch}{1.10}
\setlength{\tabcolsep}{2.3pt}
\begin{tabular}{@{}lcccccc@{}}
\toprule
\textbf{Method} & \textbf{UNI} & \textbf{VPA} & \textbf{ALT} & \textbf{SUE} & \textbf{AER} & \textbf{DEN} \\
\midrule
\multicolumn{7}{c}{\textit{R@1}} \\
\midrule
GeM      & 13.17 & 25.54 & 56.90 & 48.43 & 12.94 & 14.71 \\
CosPlace & 37.12 & 58.72 & 82.42 & 76.36 & 55.96 & 47.88 \\
MixVPR   & 42.97 & 69.55 & 83.87 & 81.88 & 67.68 & 65.29 \\
CricaVPR & 27.64 & 70.92 & 91.73 & 70.86 & 66.96 & 54.74 \\
SALAD    & 82.23 & 84.52 & 92.67 & 91.70 & 80.05 & 89.62 \\
BoQ      & 71.16 & 82.89 & 92.18 & 90.42 & 74.52 & 83.57 \\
ImAge    & 78.30 & 83.44 & 92.82 & 91.54 & 78.39 & 91.89 \\
SciceVPR & 78.11 & 79.53 & 90.90 & 90.92 & 66.03 & 73.70 \\
\textbf{GeoDDLT} & \textbf{85.98} & \textbf{87.36} & \textbf{96.12} & \textbf{95.63} & \textbf{81.43} & \textbf{93.65} \\
\midrule
\multicolumn{7}{c}{\textit{R@5}} \\
\midrule
GeM      & 27.28 & 42.13 & 72.01 & 70.33 & 28.48 & 39.43 \\
CosPlace & 58.25 & 75.20 & 89.08 & 89.93 & 76.30 & 80.31 \\
MixVPR   & 61.13 & 80.27 & 88.12 & 91.79 & 83.59 & 87.30 \\
CricaVPR & 46.20 & 83.92 & 94.54 & 85.58 & 85.82 & 86.14 \\
SALAD    & 92.77 & 90.35 & 94.89 & 97.62 & \textbf{93.24} & 98.63 \\
BoQ      & 83.69 & 90.47 & 95.19 & 96.49 & 88.43 & 96.87 \\
ImAge    & 90.29 & 90.61 & 95.19 & 97.37 & 90.88 & 98.28 \\
SciceVPR & 91.49 & 89.36 & 93.92 & 97.76 & 82.77 & 93.35 \\
\textbf{GeoDDLT} & \textbf{94.80} & \textbf{91.94} & \textbf{97.84} & \textbf{99.17} & 92.55 & \textbf{98.97} \\
\bottomrule
\end{tabular}
\end{table}

The inference trade-off depends on the operating regime.\linelabel{ln:accuracy:end}
GeoDDLT does not minimize batch-one latency, but its batch-64 throughput is only 6.0\% below SALAD and 6.8\% below BoQ.
It exceeds ImAge and SciceVPR by 27.9\% and 36.6\%, respectively.
The CNN baselines retain lower encoding and search costs but yield substantially lower recall.
GeoDDLT therefore combines high retrieval accuracy with a compact descriptor and efficient search, although it does not minimize every computational metric.

Table~\ref{tab:retrained_methods_zag_r1_r5} provides a domain-wise comparison across the six individual ZAG domains and reports both R@1 and R@5.
After retraining on Aero-Cities, GeoDDLT ranks first on every domain and improves R@1 over the strongest competing method by 1.38--3.93 points.
Four of the six margins are at least 2.84 points, while the remaining two are still positive.
Among the competing methods, SALAD achieves the highest R@1 on four of the six domains, while ImAge performs best on ALTO and DenseUAV. 
Even when the strongest competing method is selected separately for each domain, their combined mean R@1 reaches 87.20, still below the 90.03 achieved by GeoDDLT. 
This shows that the improvement of GeoDDLT is consistent across different domains. 
GeoDDLT also achieves the highest R@5 on five of the six domains.
We also show some hard examples in Fig.~\ref{fig:qualitative_retrieval}, where GeoDDLT correctly retrieves the matching satellite images while the other methods fail.

\begin{figure*}[!b]
    \centering
    \includegraphics[width=0.85\linewidth]{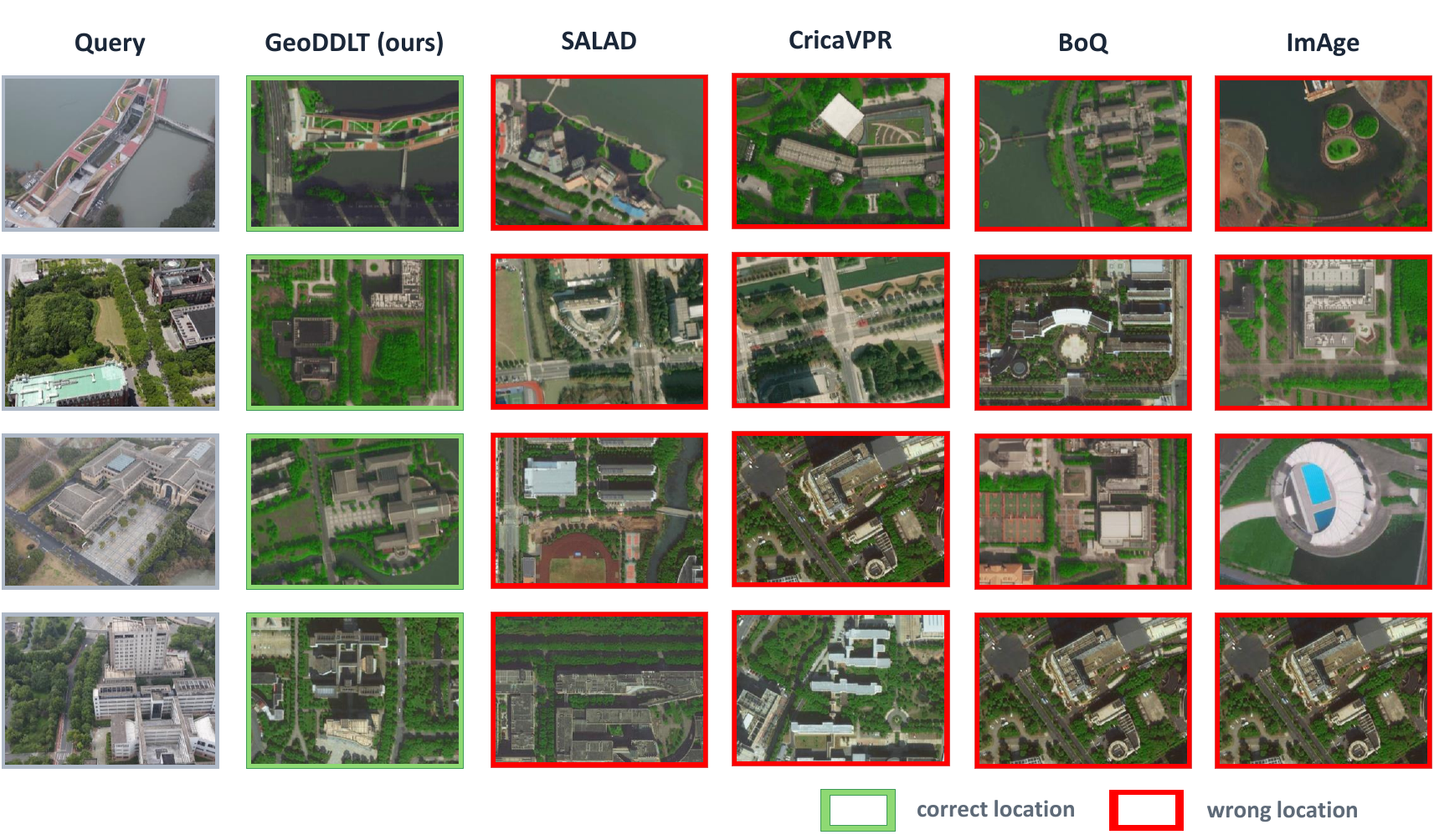}
    \caption{\GeoDDLTAdded{Qualitative results. The first column shows the four query images, and the remaining four columns show the top-1 candidates of GeoDDLT and its competitors. Green and red indicate if the prediction is correct or incorrect.}}
    \label{fig:qualitative_retrieval}
\end{figure*}

\begin{table}[t]
\centering
\footnotesize
\caption{Altitude-stratified SUES-200 comparison.
Group~A uses in-domain fine-tuning, whereas Group~B is zero-shot.
Aug. denotes offline scale-and-rotation database augmentation.
$^*$ marks published methods evaluated without fine-tuning, and bold marks the best entry in each column.}
\label{tab:augmentation_result_SUES200}
\renewcommand{\arraystretch}{1.35}
\setlength{\tabcolsep}{2.4pt}
\begin{tabular}{clcccc}
    \toprule
    \multirow{2}{*}{\textbf{Group}} & \multirow{2}{*}{\textbf{Method}} & \multicolumn{4}{c}{\textbf{R@1 (\%) Drone$\rightarrow$Satellite}} \\
    \cmidrule(lr){3-6}
    & & 150~\si{m} & 200~\si{m} & 250~\si{m} & 300~\si{m} \\
    \midrule
    \multirow{4}{*}{A}
    & Sample4Geo~\cite{deuser2023sample4geo} & 92.60 & 97.38 & 98.28 & 99.18 \\
    & MCCG~\cite{shen2023mccg} & 82.22 & 89.38 & 93.82 & 95.07 \\
    & CAMP~\cite{wu2024camp} & 95.40 & 97.63 & 98.05 & \textbf{99.33} \\
    & SafeNet~\cite{lin2024self} & 81.05 & 91.10 & 94.52 & 94.57 \\
    \midrule
    \multirow{4}{*}{B}
    & Sample4Geo$^*$ & 70.05 & 80.68 & 87.35 & 90.03 \\
    & CAMP$^*$ & 78.90 & 86.83 & 91.95 & 95.68 \\
    & \GeoDDLTAdded{GeoDDLT without Aug.} & \GeoDDLTAdded{87.59} & \GeoDDLTAdded{97.31} & \GeoDDLTAdded{98.55} & \GeoDDLTAdded{99.07} \\
    & \GeoDDLTAdded{GeoDDLT with Aug.} & \GeoDDLTAdded{\textbf{96.97}} & \GeoDDLTAdded{\textbf{98.31}} & \GeoDDLTAdded{\textbf{98.88}} & \GeoDDLTAdded{99.13} \\
    \bottomrule
\end{tabular}
\end{table}

\linelabel{ln:altitude:start}SUES-200 provides an altitude-stratified comparison between in-domain fine-tuning and zero-shot transfer.
Table~\ref{tab:augmentation_result_SUES200} separates the in-domain methods in Group~A from the zero-shot methods in Group~B.
Here, \emph{Aug.} denotes the offline database augmentation in Supplementary Sec.~III-H, using scaled and rotated satellite references. The query images, model weights, and image encoder remain unchanged.
R@1 increases monotonically with altitude for all eight entries, confirming that the 150-m condition is the most difficult one in this comparison.
Without augmentation, zero-shot GeoDDLT already exceeds the strongest published zero-shot baseline by 3.39--10.48 points across the four altitudes.
From 200 to 300~m, GeoDDLT performs comparably to or better than the strongest listed in-domain result, with a gap of at most 0.32 points, whereas the gap at 150~m is 7.81 points.

Database augmentation yields GeoDDLT gains of 9.38, 1.00, 0.33, and 0.06 points at 150, 200, 250, and 300~m, respectively. 
The improvement is most pronounced at 150~m, where the original performance is relatively lower. 
The four-altitude mean rises from 95.63 to 98.32, while the performance variation across 150--300~m decreases from 11.48 to 2.16 points. 
Augmented GeoDDLT achieves the highest result at 150--250~m and is only 0.20 points below the best listed in-domain result at 300~m.
These results show that GeoDDLT already achieves strong zero-shot transfer without augmentation, while the database-side extension closes the remaining low-altitude gap without target-domain retraining.\linelabel{ln:altitude:end}
\end{GeoDDLTAddedBlock}

\begin{GeoDDLTAddedBlock}
\subsection{Component Ablation and DDLT Analysis}
\label{sec:geoddlt_ablation}

All ablations follow the same Aero-Cities training protocol and report mean R@1/R@5 across the six ZAG target datasets without target-domain fine-tuning.

\linelabel{ln:ablation-ddlt:start}Table~\ref{tab:geovpr_core_ablation} isolates depth decoupling while retaining the same four DINOv2 states and the same total budget of 80 landmarks.
DDLT improves R@1/R@5 over the fused transport baseline by 1.88/1.27 points with ConAda and BiRCM, by 1.26/1.14 points with ConAda and no BiRCM, and by 1.57/1.61 points with FullFT5 and BiRCM.
The improvement is consistently observed across two backbone-adaptation schemes and both with and without cross-batch memory.
This consistency supports independent depth-specific assignment as the principal architectural contribution, rather than additional feature states or landmark capacity alone.\linelabel{ln:ablation-ddlt:end}

\linelabel{ln:ablation-training:start}The matched comparisons also distinguish the roles of the two training mechanisms.
ConAda improves R@1 by 0.68--1.06 points and R@5 by 0.21--0.55 points across the three available aggregation--memory settings, showing that its benefit is not tied to DDLT alone.
BiRCM improves R@1 by 0.43--1.12 points in every available matched comparison, while its R@5 changes remain between $-0.12$ and $+0.04$ points.
BiRCM therefore mainly refines the ordering of the hardest top-ranked candidates.
Its largest R@1 gain among the available comparisons occurs with DDLT.
This pattern is consistent with the intended alignment between depth-specific hard negatives and independently retained depth branches.
The full model exceeds the FullFT5, fused-OT, no-BiRCM setting by 3.06/1.70 R@1/R@5 points and achieves the best performance on both metrics.\linelabel{ln:ablation-training:end}

\begin{table}[b]
\centering
\small
\caption{\GeoDDLTAdded{Component ablation under a fixed training protocol. Both $\Delta$ columns show absolute changes from complete GeoDDLT; red denotes a decrease. Fused OP denotes the fused optimal tranport baseline, and FullFT5 denotes ordinary fine-tuning of the final five blocks.}}
\label{tab:geovpr_core_ablation}
\renewcommand{\arraystretch}{1.22}
\setlength{\tabcolsep}{2.1pt}
\begin{tabular}{llccccc}
\toprule
\textbf{Adapt.} & \textbf{Aggreg.} & \textbf{BiRCM} & \textbf{R@1} & $\Delta$\textbf{R@1} & \textbf{R@5} & $\Delta$\textbf{R@5} \\
\midrule
\textbf{ConAda} & \textbf{DDLT} & \textbf{yes} & \textbf{90.02} & -- & \textbf{95.88} & -- \\
ConAda & DDLT & no & 88.90 & \textcolor{loss}{$-1.12$} & 95.84 & \textcolor{loss}{$-0.04$} \\
ConAda & fused OT & yes & 88.14 & \textcolor{loss}{$-1.88$} & 94.61 & \textcolor{loss}{$-1.27$} \\
ConAda & fused OT & no & 87.64 & \textcolor{loss}{$-2.38$} & 94.70 & \textcolor{loss}{$-1.18$} \\
\midrule
FullFT5 & DDLT & yes & 88.96 & \textcolor{loss}{$-1.06$} & 95.67 & \textcolor{loss}{$-0.21$} \\
FullFT5 & fused OT & yes & 87.39 & \textcolor{loss}{$-2.63$} & 94.06 & \textcolor{loss}{$-1.82$} \\
FullFT5 & fused OT & no & 86.96 & \textcolor{loss}{$-3.06$} & 94.18 & \textcolor{loss}{$-1.70$} \\
\bottomrule
\end{tabular}
\end{table}

Table~\ref{tab:ddlt_design_controls} examines the number of landmarks per depth and the leave-one-depth-out composition.
Performance remains relatively stable when using 16, 20, or 32 landmarks, with a maximum R@1 difference of 0.52 points.
Among these settings, 20 landmarks achieves the highest R@1, while 16 landmarks gives a slightly higher R@5.
For the leave-one-depth-out control, we use the four branch descriptors produced by the same trained checkpoint and recompute Eq.~\eqref{eq:ddlt_compose} after setting one $\omega_d$ to zero and renormalizing the remaining weights.
No model parameters are updated.
Removing depths 8, 9, or 10 reduces R@1 by 1.99, 1.17, or 0.68 points, while removing depth~11 changes it by $+0.07$ points.
Removing depth 11 produces only a marginal change of +0.07 R@1 points in this fixed-checkpoint
recomposition. This result alone does not establish a reproducible advantage from excluding that depth, so
we retain the original four-depth descriptor. The clearer decreases observed after removing depths 8--10
support the complementary value of the retained feature states.

\linelabel{ln:ablation-export:start}The preceding ablations measure the accuracy contributions of ConAda and BiRCM.
The following check instead concerns the inference implementation of the trained ConAda and DDLT components.
The first implementation computes each effective matrix $\widetilde W$ from $\Delta_k$ and $a_k$ and executes each compact projection $\psi_d$ separately.
The second stores the same $\widetilde W$ as the corresponding backbone weight and uses the merged linear transform.
We encoded the same images with both implementations.
The largest element-wise difference between the corresponding descriptors was $2.9\times10^{-5}$, which is attributable to floating-point rounding and shows that the two implementations produce effectively identical outputs.
Storing $\widetilde W$ directly removes the matrix-reconstruction operations from the inference graph.
Merging consecutive affine maps also avoids executing $\psi_d$ as a separate layer, simplifying the encoder without introducing an adapter branch.\linelabel{ln:ablation-export:end}

\begin{table}[t]
\centering
\small
\caption{\GeoDDLTAdded{DDLT design controls. Part (b) recomposes frozen branch descriptors after removing one depth, without retraining. The $\Delta$ columns are computed relative to the 20-landmark setting in (a) and the all-depth setting in (b).}}
\label{tab:ddlt_design_controls}
\renewcommand{\arraystretch}{1.22}
\setlength{\tabcolsep}{4.0pt}
\begin{tabular}{lcccc}
\toprule
\multicolumn{5}{l}{\textit{(a) Landmark budget per depth}} \\
\textbf{Landmarks} & \textbf{R@1} & $\Delta$\textbf{R@1} & \textbf{R@5} & $\Delta$\textbf{R@5} \\
\midrule
16 & 89.53 & \textcolor{loss}{$-0.49$} & \textbf{96.02} & \textcolor{gain}{$+0.14$} \\
20 & \textbf{90.02} & -- & 95.88 & -- \\
32 & 89.50 & \textcolor{loss}{$-0.52$} & 95.81 & \textcolor{loss}{$-0.07$} \\
\bottomrule
\end{tabular}
\vspace{0.7ex}

\begin{tabular}{lcc}
\toprule
\multicolumn{3}{l}{\textit{(b) Leave-one-depth-out composition}} \\
\textbf{Composition} & \textbf{R@1} & $\Delta$\textbf{R@1} \\
\midrule
All depths & 90.02 & -- \\
Without depth 8 & 88.04 & \textcolor{loss}{$-1.99$} \\
Without depth 9 & 88.85 & \textcolor{loss}{$-1.17$} \\
Without depth 10 & 89.35 & \textcolor{loss}{$-0.68$} \\
Without depth 11 & 90.09 & \textcolor{gain}{$+0.07$} \\
\bottomrule
\end{tabular}
\end{table}

\end{GeoDDLTAddedBlock}

\begin{GeoDDLTAddedBlock}
\subsection{Training-Resource Transfer}
\label{sec:basic_retrieval_result}
We compare GeoDDLT with eight retrieval architectures: GeM \cite{radenovic2018fine}, CosPlace \cite{berton2022rethinking}, MixVPR \cite{ali2023mixvpr}, CricaVPR \cite{lu2024cricavpr}, SALAD \cite{izquierdo2024optimal}, BoQ \cite{alibey2024boq}, ImAge \cite{lu2025implicit}, and SciceVPR \cite{wan2026scicevpr}.
For each architecture, Figure~\ref{fig:training_resource_transfer} compares R@1 using available raw weights and training on Aero-Cities, UAV-VisLoc \cite{xu2024uav}, or Game4Loc \cite{ji2025game4loc}, representing remote-sensing, real-flight, and simulated supervision.
\linelabel{ln:transfer-protocol:start}All retrained models follow the checkpoint-selection protocol in Section~\ref{sec:experiment_setup}.
UAV-VisLoc and Game4Loc are training resources outside the six-domain suite, so their rows measure cross-domain transfer.\linelabel{ln:transfer-protocol:end}

\linelabel{ln:transfer-model:start}Figure~\ref{fig:training_resource_transfer} separates the effects of model design and training source.
When the training source is held fixed, GeoDDLT obtains the highest six-domain macro R@1 among all nine architectures under UAV-VisLoc, Game4Loc, and Aero-Cities training.
Its margins over the next-best architecture are 4.94, 8.61, and 3.23 points, respectively.
At the individual-domain level, it ranks first in 17 of the 18 source--domain settings. The only exception is DenseUAV under UAV-VisLoc training, where ImAge leads by 0.95 points.
The ranking therefore supports GeoDDLT's model contribution independently of the particular training resource.
\linelabel{ln:transfer-model:end}

\begin{figure}[!t]
    \centering
    \includegraphics[width=\linewidth]{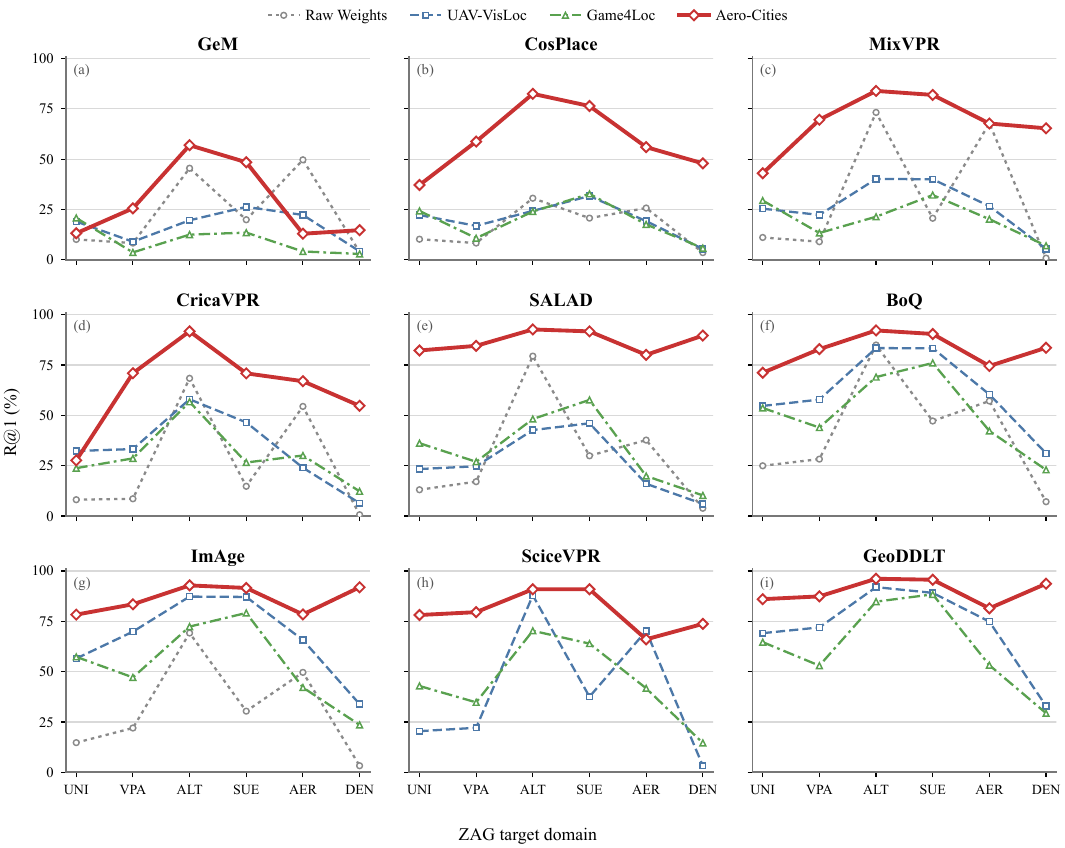}
    \caption{\GeoDDLTAdded{R@1 transfer across nine retrieval methods and six ZAG target domains.
    Each panel represents one method, while colors, line styles, and markers distinguish raw weights and training on UAV-VisLoc, Game4Loc, or Aero-Cities.}}
    \label{fig:training_resource_transfer}
\end{figure}

\begin{figure}[b]
    \centering
    \includegraphics[width=\linewidth]{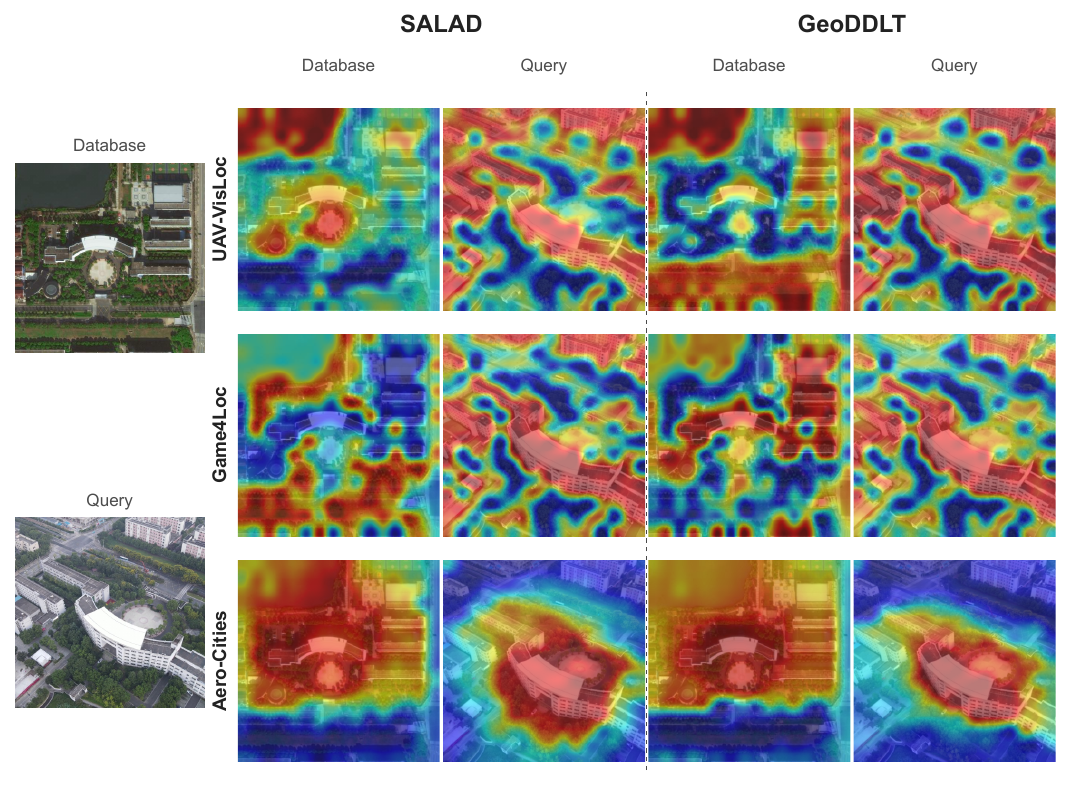}
    \vspace{-2.0ex}
    \caption{\GeoDDLTAdded{Qualitative comparison on a fixed SUES-200 database--query pair.
    The original images are shown at left. Rows correspond to models trained on UAV-VisLoc, Game4Loc, and Aero-Cities, while columns compare SALAD with GeoDDLT.
    Every heatmap is a deterministic EigenCAM projection of the normalized final DINO spatial state.}}
    \label{fig:training_source_heatmaps}
\end{figure}

\linelabel{ln:transfer-data:start}When the architecture is held fixed, Aero-Cities gives the best R@1 in 49 of the 54 method--domain comparisons.
It leads all six domains for CosPlace, SALAD, BoQ, ImAge, and GeoDDLT, five domains for MixVPR, CricaVPR, and SciceVPR, and four domains for GeM.
For GeoDDLT, Aero-Cities raises macro R@1 by 18.39 points over UAV-VisLoc and by 27.82 points over Game4Loc.
The five exceptions to the 49-of-54 result are confined to UNI and AER, showing that training-source effects still interact with the architecture and target domain.
Nevertheless, the advantage remains consistent across CNN and transformer architectures with markedly different aggregation heads and descriptor dimensions.
This cross-architecture consistency provides stronger evidence for the training resource than an improvement observed with GeoDDLT alone.\linelabel{ln:transfer-data:end}
\end{GeoDDLTAddedBlock}

\linelabel{ln:transfer-limits:start}The training resources differ in both acquisition source and geographic coverage. UAV-VisLoc contains eleven
real-flight trajectories, Game4Loc provides simulated imagery, and Aero-Cities combines satellite maps with
aerial orthoimagery across urban and natural regions. Raw weights developed for ground-level retrieval
transfer poorly to several aerial domains, while training on UAV-VisLoc or Game4Loc improves selected
architecture--domain combinations. \GeoDDLTAdded{Aero-Cities yields stronger macro transfer across the evaluated
architectures, indicating the value of broad, aligned aerial--satellite supervision.} Because the resources
differ simultaneously in scale, coverage, and image formation, this comparison establishes their combined
training-resource effect rather than isolating any one factor.\linelabel{ln:transfer-limits:end}

\begin{GeoDDLTAddedBlock}
Figure~\ref{fig:training_source_heatmaps} complements the quantitative transfer study with a controlled qualitative view.
Because the imagery is identical throughout, vertical comparisons show the effect of changing the training source within the same architecture, whereas horizontal comparisons highlight the difference between the two architectures under the same training source.
The original pair highlights a curved building, its circular forecourt, and the surrounding road and vegetation.
Aero-Cities training produces a more coherent cross-view response than UAV-VisLoc or Game4Loc training for both architectures.
Across the three training sources, GeoDDLT more consistently concentrates compatible responses on the shared place-defining structures than SALAD, in agreement with the quantitative trends in Figure~\ref{fig:training_resource_transfer}.
Together, these comparisons show that both the training source and the depth-preserving design contribute to the observed cross-view correspondence.

\end{GeoDDLTAddedBlock}

\subsection{Geographic Neighbors Verification}
\label{sec:GNV_module}

\begin{figure}[t]
    \centering
    \subfloat[Continuous AgEagleVPR flight trajectories.]{%
        \includegraphics[width=\linewidth]{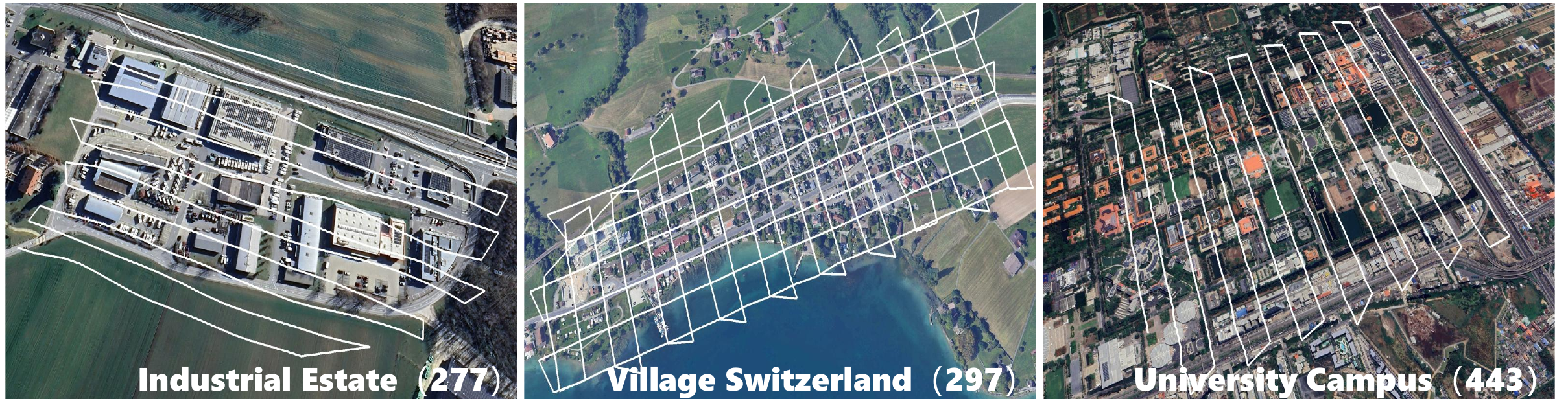}}
    \\[1.5ex]
    \subfloat[GNV reranking examples.]{%
        \includegraphics[width=\linewidth]{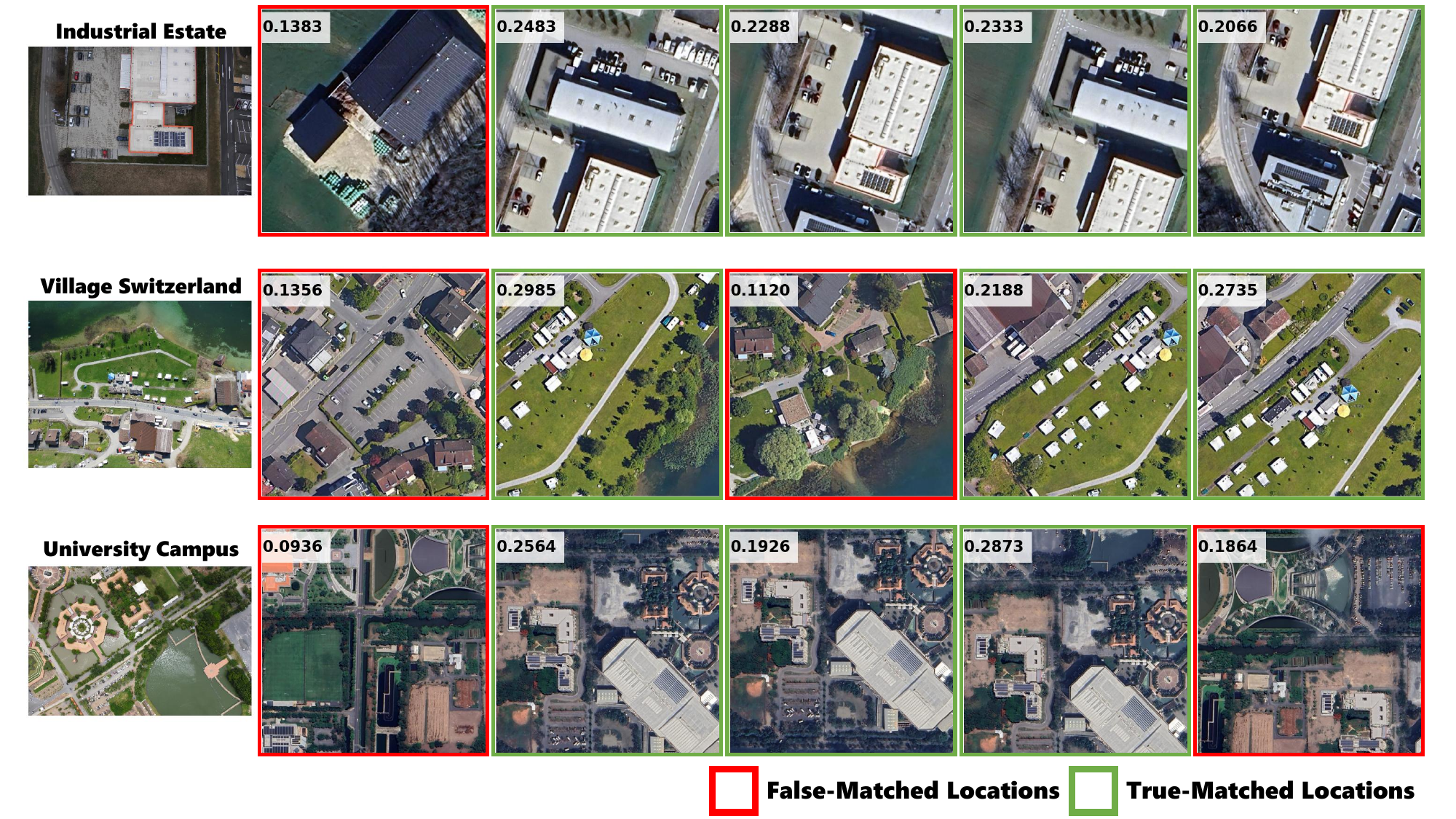}}
    \vspace{1.5ex}
    \caption{AgEagleVPR evaluation setting and qualitative GNV results.
    (a) Three city-scale trajectories, annotated with the city and number of aerial frames.
    (b) One initially incorrect SALAD retrieval from each trajectory. Geographic-neighborhood support promotes the correct candidate.}
    \label{fig:verification_evaluation}
\end{figure}

A controlled evaluation of geographic-neighborhood agreement requires reliable map coordinates and spatially continuous database coverage.
The public ZAG domains are designed primarily for image-level retrieval, and several contain discrete places or insufficiently overlapping map regions, including University-1652 \cite{zheng2020university} and VP-Air \cite{schleiss2022vpair}.
They therefore do not provide the dense local neighborhoods needed for this experiment.
To establish an appropriate evaluation setting, we construct AgEagleVPR from public AgEagle flight resources\footnote{\url{https://ageagle.com/resources/?filter_by=data-set}} and corresponding satellite maps.
The data comprise continuous trajectories in three cities (Fig.~\ref{fig:verification_evaluation}(a)).
We use IE, VS, and UC to denote the Industrial Estate, Village Switzerland, and University Campus datasets, respectively.
Sliding-window map crops overlap spatially and match the aerial image size.
\GeoDDLTAdded{\linelabel{ln:gnv-parameters:start}We set $K=20$ and $(w_1,w_2,w_3)=(1,1,1000)$ for all GNV experiments.
The neighborhood radius $\rho$ is 100~\si{m} for the industrial-estate and Switzerland-village sequences and 200~\si{m} for the university-campus sequence.\linelabel{ln:gnv-parameters:end}}

\begin{GeoDDLTAddedBlock}
\linelabel{ln:gnv-results:start}Because GNV can be applied to different global descriptors, we evaluate Aero-Cities-trained GeM \cite{radenovic2018fine}, SALAD \cite{izquierdo2024optimal}, and GeoDDLT with and without reranking.
Table~\ref{tab:verification-results} reports recall at the best match for all three trajectories.
Before reranking, GeoDDLT already gives the strongest result among the three descriptors on every trajectory.
Across the nine method--trajectory pairs, GNV improves eight and yields an unweighted mean gain of 3.08 points.
The method-level mean gains are 2.04 points for GeM, 4.85 points for SALAD, and 2.35 points for GeoDDLT, but the trajectory-level behavior is not uniform.
GeM and SALAD improve on all three trajectories, whereas GeoDDLT gains 6.06 and 4.97 points on VS and UC but loses 3.97 points on IE.
\linelabel{ln:gnv-results:end}

\linelabel{ln:gnv-limits:start}This variation exposes both the operating mechanism and a boundary of GNV.
Because it only reorders the initial top-$K$ list, it cannot recover a correct place that the base descriptor did not retrieve.
This is consistent with the relatively small gains for the much weaker GeM baseline.
Conversely, the result on the IE dataset shows that neighborhood-based reranking can disturb a stronger initial visual ordering on some trajectories.
GNV should therefore be regarded as an inexpensive optional reranker for suitable spatial databases, rather than a uniformly beneficial replacement for descriptor quality.\linelabel{ln:gnv-limits:end}

The time column in Table~\ref{tab:verification-results} measures retrieval and excludes descriptor extraction.
Exact Faiss search \cite{johnson2019billion} takes 0.01--0.13~ms per query across the three methods, and GNV adds only 0.04--0.05~ms on average.
This addition is about 1\% or less of the corresponding batch-one encoding latency in Table~\ref{tab:all_methods_efficiency}.
Despite SALAD receiving the largest reranking gain, GeoDDLT with GNV retains a 4.76-point advantage in mean recall over SALAD with GNV, further separating the contribution of the base representation from that of coordinate-based reranking.
The existing local-feature geometric verification pipelines report substantially higher cost than the coordinate-only GNV operation \cite{hausler2021patch, he2024aerialvl, yu2024gv}.
\end{GeoDDLTAddedBlock}

\begin{table}[t]
\belowrulesep=0pt
\aboverulesep=0pt
\centering
\caption{GNV results on the three AgEagleVPR trajectories. $\Delta_{\mathrm{Baseline}}$ is the absolute change from the corresponding model without GNV. \GeoDDLTAdded{Time measures exact CPU FAISS retrieval and the CPU GNV reranking operation, excluding descriptor extraction.}}
\label{tab:verification-results}
\renewcommand{\arraystretch}{1.35}
\setlength{\tabcolsep}{3.0pt}
\small
\begin{tabular}{l|c|cc|c}
        \toprule
        \multirow{2}{*}{\textbf{Areas}} & \multirow{2}{*}{\textbf{Methods}} & \textbf{Recall at Best} & \textbf{$\Delta_{\text{Baseline}}$} & \textbf{Time} \\
        & & (\%) & (\%) & (\si{ms}) \\
        \midrule
        \multirow{6}{*}{IE}
        & GeM & 36.46 & -- & \GeoDDLTAdded{0.01} \\
        & GeM with GNV & 38.99 & \textcolor{gain}{$+2.53$} & \GeoDDLTAdded{0.05} \\
        \cmidrule(r){2-5}
        & SALAD & 74.37 & -- & \GeoDDLTAdded{0.05} \\
        & SALAD with GNV & 81.59 & \textcolor{gain}{$+7.22$} & \GeoDDLTAdded{0.10} \\
        \cmidrule(r){2-5}
        & \GeoDDLTAdded{GeoDDLT} & \GeoDDLTAdded{\textbf{85.20}} & \GeoDDLTAdded{--} & \GeoDDLTAdded{0.03} \\ 
        & \GeoDDLTAdded{GeoDDLT with GNV} & \GeoDDLTAdded{81.23} & \GeoDDLTAdded{\textcolor{loss}{$-3.97$}} & \GeoDDLTAdded{0.08} \\
        \midrule
        \multirow{6}{*}{VS}
        & GeM & 17.51 & -- & \GeoDDLTAdded{0.02} \\
        & GeM with GNV & 18.18 & \textcolor{gain}{$+0.67$} & \GeoDDLTAdded{0.06} \\
        \cmidrule(r){2-5}
        & SALAD & 80.81 & -- & \GeoDDLTAdded{0.09} \\
        & SALAD with GNV & 81.82 & \textcolor{gain}{$+1.01$} & \GeoDDLTAdded{0.14} \\
        \cmidrule(r){2-5}
        & \GeoDDLTAdded{GeoDDLT} & \GeoDDLTAdded{83.84} & \GeoDDLTAdded{--} & \GeoDDLTAdded{0.07} \\
        & \GeoDDLTAdded{GeoDDLT with GNV} & \GeoDDLTAdded{\textbf{89.90}} & \GeoDDLTAdded{\textcolor{gain}{$+6.06$}} & \GeoDDLTAdded{0.11} \\
        \midrule
        \multirow{6}{*}{UC}
        & GeM & 13.32 & -- & \GeoDDLTAdded{0.03} \\
        & GeM with GNV & 16.25 & \textcolor{gain}{$+2.93$} & \GeoDDLTAdded{0.07} \\
        \cmidrule(r){2-5}
        & SALAD & 49.66 & -- & \GeoDDLTAdded{0.13} \\
        & SALAD with GNV & 55.98 & \textcolor{gain}{$+6.32$} & \GeoDDLTAdded{0.17} \\
        \cmidrule(r){2-5}
        & \GeoDDLTAdded{GeoDDLT} & \GeoDDLTAdded{57.56} & \GeoDDLTAdded{--} & \GeoDDLTAdded{0.08} \\
        & \GeoDDLTAdded{GeoDDLT with GNV} & \GeoDDLTAdded{\textbf{62.53}} & \GeoDDLTAdded{\textcolor{gain}{$+4.97$}} & \GeoDDLTAdded{0.12} \\
        \midrule
        \multirow{3}{*}{Avg.}
        & GeM & \multicolumn{2}{c|}{\textcolor{gain}{$+2.04$}} & \GeoDDLTAdded{(\textcolor{loss}{$\uparrow 0.04$})} \\
        \cmidrule(r){2-5}
        & SALAD & \multicolumn{2}{c|}{\textcolor{gain}{$+4.85$}} & \GeoDDLTAdded{(\textcolor{loss}{$\uparrow 0.05$})} \\
        \cmidrule(r){2-5}
        & \GeoDDLTAdded{GeoDDLT} & \multicolumn{2}{c|}{\GeoDDLTAdded{\textcolor{gain}{$+2.35$}}} & \GeoDDLTAdded{(\textcolor{loss}{$\uparrow 0.04$})} \\
        \bottomrule
    \end{tabular}
\end{table}

\linelabel{ln:gnv-qualitative:start}Figure~\ref{fig:verification_evaluation}(b) shows one query from each trajectory and the top five SALAD candidates.
The annotated neighbor score promotes candidates supported by nearby retrieved patches when the highest raw-similarity match is geographically isolated.
\GeoDDLTAdded{These examples illustrate the successful operating case of GNV, while the negative result on the IE dataset in Table~\ref{tab:verification-results} reveals an important limitation.
Together, they show that geographic support can complement pure feature-similarity search when reliable coordinates and dense map coverage are available.\linelabel{ln:gnv-qualitative:end}}

\section{Conclusion}
\label{sec:conclusion}
This paper investigated large-scale aerial visual geo-localization with the goal of improving retrieval generalization, accuracy, and robustness. \GeoDDLTAdded{We presented GeoDDLT, a framework relying on DDLT that learns independent landmark-transport spaces from four DINOv2 feature states and combines them into one
5,120-D descriptor. 
ConAda controls direct adaptation of selected backbone weight matrices, while BiRCM supplies different-place, cross-view hard negatives to the corresponding depths. 
The reported six-domain ZAG evaluation gives mean R@1/R@5 of 90.03/95.88, and controlled ablations support the
contributions of depth-specific transport and its complementary training mechanisms.} 
We also introduced Aero-Cities, a large-scale training resource built from geographically aligned aerial and satellite imagery.
\GeoDDLTAdded{Its supervision yields the best R@1 in 49 of 54 method--domain comparisons in the training-resource transfer evaluations.} 
For deployment, offline database augmentation improves robustness to altitude and
orientation changes, while GNV provides an inexpensive optional reranking extension for spatially contiguous
map databases. \GeoDDLTAdded{These results support the complementary roles of retrieval architecture, aerial--satellite
supervision, and database-side processing in practical aerial geo-localization.}

\section*{Acknowledgment}
This work was supported in part by the Tsinghua-Toyota Joint Research Fund, the National Natural Science Foundation of China under Grant 62273195, and the Beijing Natural Science Foundation under Grant L252095.

\typeout{} 
{
\bibliographystyle{IEEEtran}
\bibliography{references}
}

\end{document}